\documentclass[lettersize,journal]{IEEEtran}

\usepackage{graphicx} 
\usepackage{amsmath,bm,times} 
\usepackage{amssymb}  

\usepackage{enumitem}
\usepackage{subfigure}
\usepackage{cite}
\usepackage{soul}
\usepackage{balance}
\usepackage{tabularx}
\usepackage{url}

\usepackage{multirow}
\usepackage{multicol}
\usepackage{booktabs}
\usepackage[linesnumbered, ruled, vlined]{algorithm2e}
\usepackage[textsize=footnotesize]{todonotes}
\usepackage[hidelinks]{hyperref}
\usepackage{xcolor}

\title{\LARGE \bf
An Integrated Framework for Robotic Assembly Sequence Discovery with Gripper-Aware Feasibility and Force-Guided Execution
}

 \author{Anton Kim, Chang Shu, Aigerim Nurbayeva, and Shinkyu Park
 \thanks{The work was supported by funding from King Abdullah University of Science and Technology (KAUST).}
 \thanks{The authors are with Electrical and Computer Engineering, KAUST, Thuwal, 23955-6900, Kingdom of Saudi Arabia. Emails:
         {\tt\small \{anton.kim, chang.shu, aigerim.nurbayeva, shinkyu.park\}@kaust.edu.sa }}%
\thanks{This work has been submitted to the IEEE for possible publication. Copyright may be transferred without notice, after which this version may no longer be accessible.}
 }

\begin{document}
\maketitle
\thispagestyle{empty}
\pagestyle{empty}

\begin{abstract}
We present an integrated framework for automated robotic assembly sequence planning of multi-part structures, combining graph-based planning, gripper-aware feasibility recovery, learned computational acceleration, and force-guided execution on a physical robot. The assembly problem is formulated as a search over a graph in which each node represents a structurally stable subassembly and each edge corresponds to a feasible assembly action, evaluated through a multi-level hierarchy that applies inexpensive stability and dislocation checks before high-fidelity physics simulation. When gripper geometry disconnects the assembly graph, we restore connectivity with a non-prehensile pushing skill and a sampling-based method for identifying grasp-to-push transitions. Since edges verified as feasible without considering gripper geometry typically remain feasible once it is included, we train a Graph Neural Network (GNN) on less expensive gripper-unaware labels to prioritize candidate assembly sequences, relying on downstream verification and grasp-to-push recovery for the exceptions. Within the full framework, this prioritization reduces pre-feasibility checking time by $89\%$ across 24 assembly sets. The complete framework is validated on a physical UR10e platform, completing multi-part assemblies of up to 12 parts with force servoing for contact-force regulation.

\vspace{1em}
\textit{Note to Practitioners}---Assembly sequences and robot motions for multi-part products are typically hand-scripted and must be rewritten whenever the design changes. Automating this is hard: the number of possible sequences grows explosively with part count, and existing planners either ignore the gripper's physical shape, producing plans a real robot cannot execute, or rely on slow, exhaustive trial-and-error simulation. This paper presents an integrated framework that automatically discovers and executes an assembly sequence for a known set of parts and target poses, accounting for gripper geometry and falling back on pushing when direct grasping is infeasible. A learned sequence-prioritization component accelerates planning without weakening the framework's feasibility guarantees, since every plan it proposes is still verified before execution. Notably, it is trained on labels computed without simulating the gripper, which are far cheaper to generate and a reliable proxy for gripper-aware feasibility; the rare exceptions are caught by the framework's own verification rather than passed on to the user. Across our experiments, this prioritization cuts the time spent on feasibility pre-checks by 89\%. Given only 3D part models and target poses, the system plans and executes assemblies of up to a dozen parts on a UR10e with a standard two-finger gripper, camera, and force-torque sensor. Limitations include a restriction to unit-cube parts and reliance on a single arm; moreover, when no learned candidate is verified, the framework falls back on a search whose cost still grows combinatorially with the number of parts. Extending to arbitrary geometries, dual-arm assembly, and further reducing planning time at scale are directions for future work.
\end{abstract}

\begin{IEEEkeywords}
Robotic assembly, assembly sequence planning, graph neural networks, non-prehensile manipulation, force control.
\end{IEEEkeywords}

\begin{figure}
    \centering
    \includegraphics[width=0.95\linewidth]{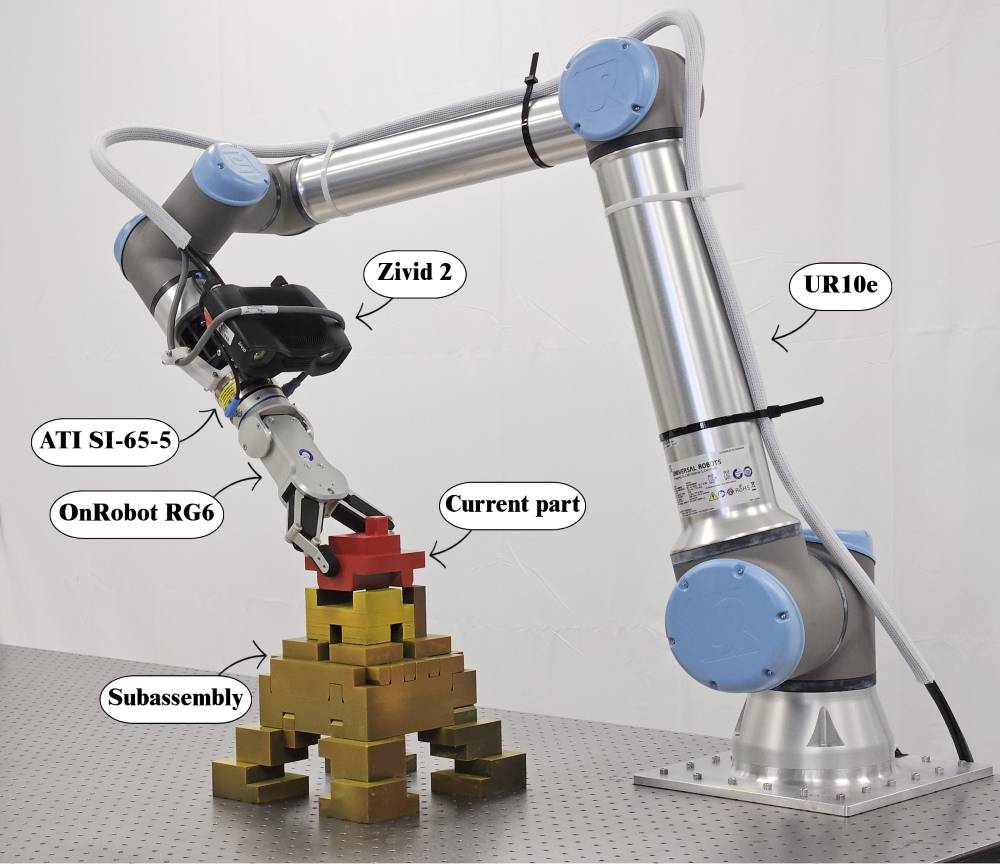}
    \caption{The robotic assembly setup: a UR10e manipulator with a two-finger gripper, a Zivid 2 structured-light camera for part localization, and an ATI force/torque sensor for contact-force guidance.}
    \label{fig:setup_labeled}
\end{figure}

\section{Introduction}
Automated robotic assembly holds significant promise for manufacturing applications, yet deploying it reliably on real hardware remains challenging. Physical assembly demands not only a valid plan---a collision-free sequence of manipulator motions that places each part at its designated target pose---but also accurate part localization, robust grasp execution, and precise contact-force control during insertion. Fig.~\ref{fig:setup_labeled} illustrates the robotic assembly system investigated in this paper, which integrates a 3D structured-light camera for part localization, a two-finger gripper for manipulation, and a force/torque sensor for contact-force guidance.

A key challenge in robotic assembly planning is the combinatorial complexity of the search space. We formulate the problem as a search over an assembly graph, in which each node represents a subassembly---a physically stable configuration comprising a subset of parts---and each edge represents a feasible assembly action that adds a new part to an existing subassembly via collision-free and force-guided robot motion. The size of this graph grows exponentially with the number of parts, and evaluating each edge is itself computationally expensive: it requires both identifying a feasible grasp configuration and solving a motion-planning problem to verify that the robot can place the part at its target pose without collision.

Complexity is further increased by the need to employ multiple manipulation skills. Some parts cannot be grasped and placed directly---the gripper may collide with the existing subassembly---and must instead be guided into their target poses through contact. We demonstrate how a robot can address this using both a \textit{prehensile} skill---grasping---and a \textit{non-prehensile} skill---two-contact pushing---with force/torque feedback used to regulate contact forces during insertion and compensate for pose estimation errors.

To make planning tractable, we adopt a hierarchy of feasibility checks of increasing computational cost, following~\cite{8629046}: inexpensive geometric checks quickly prune infeasible graph candidates, while the surviving candidates are subjected to higher-fidelity evaluations that also produce the manipulator motions required for each assembly action. We further observe empirically that edges verified as feasible without considering gripper geometry typically remain feasible once gripper geometry is included, and exploit this near-equivalence, together with the substantially higher cost of simulating gripper collision at data-generation scale, to accelerate the search with a learned sequence planner (detailed in the contributions below). Crucially, this planner serves to guide the search rather than to replace its feasibility checks, so every plan the framework produces remains verified through the same physics simulation-based evaluation regardless of how it was proposed.

The primary contribution of this work is a fully integrated system for robotic assembly sequence planning and execution, combining graph-based sequence planning, gripper-aware feasibility recovery, learned computational acceleration, and sensor-driven, force-guided execution on physical hardware. Rather than proposing any single planning or learning technique in isolation, this work is a systems contribution that integrates the perception, actuation, and force-sensing components described above with a feasibility-verified graph search accelerated by learned prioritization, and validates this integration end-to-end on real hardware. Specifically, we make the following contributions:
\begin{itemize}
    \item Building on the graph-based assembly sequence formulation of~\cite{8629046, jimenez2013survey}, in which each node represents a physically stable subassembly and each edge corresponds to a feasible assembly action, we identify a key limitation: gripper geometry introduces additional collision constraints that can render otherwise feasible assembly actions infeasible, potentially disconnecting the assembly graph. We address this by augmenting the action set with a non-prehensile pushing skill and proposing a sampling-based method for identifying effective transition points between grasping and pushing, thereby restoring graph connectivity. Empirically, this multi-skill action set closes most of the gap between gripper-unaware and gripper-aware feasibility, a finding we exploit directly in our learned sequence planner.
    
    \item Identifying a feasible assembly sequence requires evaluating candidate edges---computing feasible grasp configurations and collision-free trajectories---and relies on costly exhaustive path search. We accelerate this process with a Graph Neural Network (GNN) that prioritizes promising candidate sequences through the assembly graph ahead of high-fidelity evaluation; the GNN is supervised on labels covering every edge of the unconstrained graph and decoded by a shortest path search over complete sequences. Guided by our empirical finding that gripper-unaware and gripper-aware feasibility largely agree, we train the GNN on gripper-unaware labels, substantially reducing the cost of data generation. The GNN serves purely as a computational accelerator within our feasibility-verified graph-search framework, reducing pre-feasibility checking time by $89\%$ without weakening the feasibility guarantees the framework provides.
    
    \item We close the loop between planning and physical execution: part poses are estimated online via multi-view point-cloud registration, and assembly motions are executed under a Model Predictive Controller with force/torque feedback for contact-force regulation and pose-error compensation. We validate the complete system on a physical UR10e platform across multi-part assembly tasks of increasing complexity, including 7-part soma cubes requiring pushing and a 12-part tower requiring force-guided insertion.
\end{itemize}
Our approach differs from prior learning-based methods for assembly planning: rather than relying on a learned model to determine the assembly sequence directly, we retain graph search as the mechanism that guarantees feasibility, and use learning only to guide and accelerate that search. This preserves the interpretability and correctness guarantees of graph-based planning while substantially reducing its computational cost, and distinguishes our framework from approaches in which a learned model's output is trusted as the final sequence.

The remainder of the paper is organized as follows. Section~\ref{sec:literature_review} reviews relevant literature. Section~\ref{sec:formulation} formulates the assembly sequence planning problem, and Section~\ref{sec:graph_construction} presents the assembly graph construction framework. Section~\ref{sec:learning_model} introduces the learned sequence planner, and Section~\ref{sec:experiments} reports experimental results. Section~\ref{sec:conclusion} concludes the paper and discusses its limitations and directions for future work.

\section{Literature Review} \label{sec:literature_review}
Robotic assembly can be viewed as a task and motion planning (TAMP) problem~\cite{annurev:/content/journals/10.1146/annurev-control-091420-084139}, since it requires integrating high-level sequence planning with low-level motion planning to produce robot actions that are both logically consistent and physically executable. Our work sits at this intersection: we search over a graph of physically stable subassemblies, using a learned model to guide the search and physical sensors---a 3D camera and a force/torque sensor---to close the loop on real hardware.

\subsubsection{Assembly Sequence Planning}

A foundational challenge in assembly planning is the exponential growth of the search space with the number of parts. \cite{8629046} addresses this by computing assembly sequences via depth-first search with iterative feasibility refinement: each detected infeasibility is converted into a symbolic rule that prunes the search tree, and inter-part contact types (e.g., \texttt{in-touch}, \texttt{screw-in}) are explicitly encoded to enable richer constraint reasoning than purely geometric checks. Our work adopts a similar hierarchy of feasibility checks, in which cheap stability and dislocation tests precede costly gripper-aware evaluation, but replaces symbolic rules with a learned model to prioritize which candidates reach the expensive stage.

\cite{8767959} introduces the disassembly interference graph~(DIG), which encodes how each part blocks the removal of every other part and is used to identify assembly steps that can be parallelized. Such pairwise blocking relations are computed once from part geometry and are, in our terms, a gripper-unaware necessary condition; our dislocation test plays the same pruning role, but the surviving candidates are then subjected to gripper-aware simulation, since a part that no other part blocks may still be unreachable by the gripper. \cite{champatiray2023optimal} observes that conventional sequence planners ignore the geometry of the robotic tool, producing theoretically valid but physically unexecutable plans; their approach integrates tool-specific constraints directly at the planning level. Our framework addresses the same concern through explicit gripper-collision checks during edge evaluation, but goes further: rather than only rejecting actions that the gripper cannot execute, we restore the resulting lost connectivity by adding a non-prehensile pushing skill and the grasp-to-push action it enables.

The assembly-by-disassembly paradigm~\cite{https://doi.org/10.1111/cgf.142660, 594555} underlies our motion planning strategy: we compute feasible disassembly paths in simulation and reverse them to obtain assembly motions. ASAP~\cite{10611595} extends this paradigm using GNN-based sequence planning with physics-based simulation, validating on parts with complex geometries. Our framework shares both ingredients, but differs in what the learned model is asked to do and in how plans are validated: ASAP evaluates feasibility with a disembodied gripper or none at all, whereas our edge evaluation simulates the specific two-finger gripper and its collisions with the subassembly, and our plans are executed on hardware rather than verified in simulation alone. \cite{9515665} takes a dual-arm approach to assembling soma blocks---the same task family used in our experiments---integrating stability, graspability, and assemblability analyses to compute optimal assembly directions per part. Their analyses are applied to a fixed decomposition of the soma cube with two arms available to hold and place parts, while we search over decompositions with a single arm and recover the cases where no grasp exists by pushing.

\subsubsection{Physical Assembly Systems}

Several works perform assembly with a predefined sequence rather than searching for one. \cite{doi:10.1126/scirobotics.aat6385} demonstrates full IKEA-chair assembly using pre-programmed spiral search and geometric path planners to move parts between hard-coded states. \cite{9982262} captures the relative 6D pose between each pair of blocks during 3D modeling and uses a 3-axis calibration technique---placing the object on a flat surface and performing two orthogonal grasps---to eliminate positional and rotational errors at execution time. Both rely on the sequence being fixed in advance, so the burden falls entirely on execution accuracy; our framework instead plans the sequence autonomously and absorbs pose error online, through multi-view point-cloud registration with the Open3D library~\cite{Zhou2018} and force-guided insertion.

Contact-rich insertion is a recurring challenge in physical assembly. \cite{845306} addresses sensor-based assembly by combining visual and force/torque sensing, exploiting the coupling between end-effector position and contact forces through sensor stiffness to implement a position-based force controller. \cite{8793542} presents a framework for force-sensitive manipulation based on adaptive impedance control and meta-parameter design, demonstrated on peg-in-hole tasks. \cite{9561029} represents assembly skills as sequences of parameterized manipulation primitives---functions of sensor data that regulate velocity and force---with the sequencing of primitives determined via reinforcement learning. These works study insertion as the task itself, on one or a few mating pairs; in our setting insertion is one step of a long sequence, and the controller must also avoid disturbing the subassembly already built. We therefore rely on force/torque feedback for contact-force regulation as they do, but implement it by switching between a pose-tracking model predictive controller and an admittance controller as the part approaches its target, rather than through impedance control or reinforcement-learned sequencing.

\cite{tian2025fabrica} investigates dual-arm assembly of multi-part objects, combining RRT-based motion planning with reinforcement learning for assembly sequencing. \cite{factory_rss} presents \textit{Factory}, a physics-simulation toolkit for contact-rich assembly that combines SDF collisions and a Gauss--Seidel solver integrated with PhysX and Isaac Gym. While these works demonstrate strong simulation results, physical validation on multi-part assemblies requiring both grasping and pushing remains limited---a gap our work addresses.

\subsubsection{Learning for Assembly Planning}

A growing body of work applies machine learning to assembly planning. \cite{pmlr-v164-funk22a} proposes a GNN to determine sequential pick-and-place actions from structured state representations, without a predefined task plan or goal poses. \cite{pmlr-v162-ghasemipour22a} develops a GNN-based actor-critic framework for blueprint-guided block assembly, though it adopts a simplified sphere-shaped gripper and assumes magnetic inter-block connections. \cite{7363584} introduces a learning-from-demonstration framework that uses an EM-like algorithm to segment demonstrations into reusable motion primitives applicable to assembly tasks. In each case the learned model determines the actions that are executed; in ours it only orders the candidates that the feasibility checks of Section~\ref{sec:graph_construction} then verify, so an incorrect prediction costs search effort rather than producing an unexecutable plan.

Closest to our sequence planner is S2A~\cite{chang_robotic_assembly}, which scores assembly actions with a GNN over the unconstrained subset graph, trains the scores by reinforcement learning with a delayed reward, and decodes sequences by beam search. We adopt its graph formulation and its emphasis on goal reachability, but differ in three respects. First, rather than learning from rewards observed only along the edges its policy visits, we supervise the scores directly with labels obtained by evaluating every edge of the unconstrained graph. Second, we replace beam search with a shortest path search over complete sequences, so that a sequence passing through a dead end is penalized by the low score of the infeasible edge it must later contain, rather than relying on each individual score to anticipate that dead end before the alternatives are pruned. Third, whereas S2A flattens the node occupancy grid into a fixed-length vector, we encode it with a 3D convolutional network and adaptive pooling, allowing a single model to be trained across assemblies with different voxel grid sizes. Beyond these methodological differences, S2A evaluates every candidate action with gripper-aware RRT$^*$ planning, with neither inexpensive pre-filtering nor a means of restoring the connectivity that gripper collisions remove, and its hardware demonstration is limited to a Jenga tower. Our planner is evaluated on soma cube, house, and tower assemblies, its candidates are verified through a hierarchy that defers gripper-aware evaluation to the edges that survive inexpensive tests, and, for the soma cube and tower assemblies, its sequences are executed on hardware with force-guided insertion.

\section{Problem Formulation}
\label{sec:formulation}

The goal of robotic assembly is to generate a sequence of manipulator motions that places each part into its designated target pose, while avoiding collisions between parts and between the manipulator and any part throughout execution. We formalize this as the following long-horizon optimal control problem:
\begin{align*}
  &\min_{T,\, u(0),\, \dots,\, u(T-1)} \, T \\
  &\begin{aligned}
    \text{s.t.} \quad
    & \mathrm x (t+1) = f_\text{robot}(\mathrm x (t), \mathrm u (t)), && t \in \{0, \dots, T-1\}, \\
    & \mathrm y^{(i)} (t+1) = f_\text{part}^{(i)}(\mathrm x (t), \mathrm y^{(i)} (t)), && i \in \{1, \dots, M\}, \\
    & && t \in \{0, \dots, T-1\}, \\
    & g_{\text{collision}}(\mathrm x(t), \mathrm y (t)) \leq 0, && t \in \{0, \dots, T\}, \\
    & g_{\text{goal}}(\mathrm y (T)) \leq 0, \nonumber
  \end{aligned}
\end{align*}
where $\mathrm{x}(t)$ and $\mathrm{u}(t)$ denote the robot state (joint angles) and control input (joint velocities) at time $t$, respectively. The state of the $i$-th part is $\mathrm{y}^{(i)}(t) = (\mathrm{p}^{(i)}(t), \mathrm{q}^{(i)}(t))$, with $\mathrm{p}^{(i)}$ its position and $\mathrm{q}^{(i)}$ its orientation; the collective part state is $\mathrm{y}(t) = (\mathrm{y}^{(1)}(t), \dots, \mathrm{y}^{(M)}(t))$. The constraint $g_{\text{collision}}(\mathrm x(t), \mathrm y (t)) \leq 0$ enforces collision-free motion throughout execution, accounting for the geometries of both the robot and the parts, and the terminal constraint $g_{\text{goal}}(\mathrm{y}(T)) \leq 0$ requires every part to reach its designated assembly pose at time $T$; given desired poses $\{\mathrm{y}_\mathrm{d}^{(i)}\}_{i=1}^{M}$, a natural instantiation is
\begin{equation}
    g_{\text{goal}}(\mathrm{y}(T)) = 
    \max_{i \in \{1,\ldots,M\}} 
    \|\mathrm{y}^{(i)}(T) - \mathrm{y}_\mathrm{d}^{(i)}\|_2 - \epsilon,
\end{equation}
where $\epsilon > 0$ is the allowable assembly tolerance.

This problem is intractable to solve directly: the horizon spans an entire assembly, the decision variables are continuous robot motions, and the combinatorics of part ordering are implicit in the terminal constraint. We therefore do not solve it as stated; it serves instead to define what a valid assembly plan is. Our framework targets a tractable relaxation in which we seek a \emph{feasible} rather than a time-optimal plan, by searching over a discrete abstraction of the continuous state space in which parts are placed one at a time and are never repositioned once placed.

\begin{figure*}
    \centering
    \includegraphics[width=1.0\linewidth]{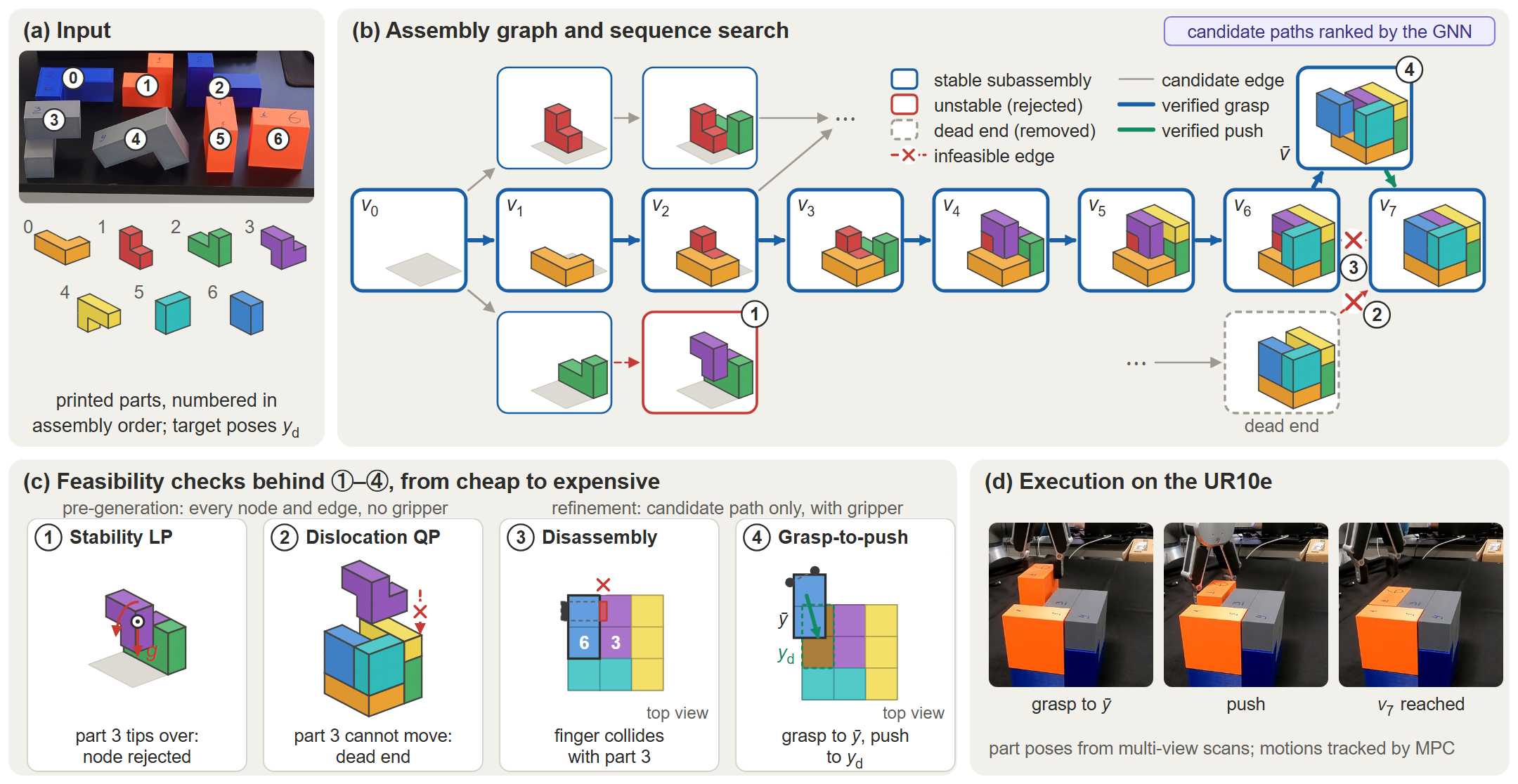}
    \caption{Assembly sequence planning on a seven-part soma cube (the set of Fig.~\ref{fig:soma2}). (a)~Inputs: part models and target poses. (b)~Assembly graph: each node is a subassembly and each edge adds one part. Pre-generation keeps stable subassemblies and edges whose part can be dislocated without gripper awareness (grey); unstable nodes (red) and dead ends (dashed) are removed. The edges of a candidate path are then verified with gripper awareness (blue). Edge $(v_6, v_7)$ fails because no grasp of the last part is collision-free, so the graph is expanded with $\bar v$: the part is grasped to an intermediate pose $\bar{\mathrm y}^{(i)}$ and pushed into place (green). (c)~The checks behind \textcircled{\scriptsize 1}--\textcircled{\scriptsize 4}, from cheap to expensive. (d)~Execution of $v_6 \to \bar v \to v_7$ during experiment.}
    \label{fig:assembly_sequence_planning}
\end{figure*}

The abstraction is an assembly graph: a directed graph $G = (\mathbb{V}, \mathbb{E})$ in which each node represents a structurally stable intermediate part configuration, referred to as a \textit{subassembly}~\cite{jimenez2013survey}; see Fig.~\ref{fig:assembly_sequence_planning}. Each node $v \in \mathbb{V}$ is associated with the composite part state $\mathrm{y}_v = \{\mathrm{y}^{(i)}\}_{i \in \mathcal{P}(v)}$, where $\mathcal{P}(v)$ denotes the set of part indices in the subassembly at node $v$.\footnote{Explicit time dependence is omitted as the problem is formulated over a discrete graph.} An edge $(v', v) \in \mathbb{E}$ indicates that the robot can transition from $\mathrm{y}_{v'}$ to $\mathrm{y}_v$ by assembling the parts in $\mathcal{P}(v) \setminus \mathcal{P}(v')$ using a manipulation skill from a predefined set---in this work, grasping and two-contact pushing.

The output of the graph search is an assembly sequence $(\mathrm{y}_{v_0}, \dots, \mathrm{y}_{v_K})$, where $\mathrm{y}_{v_0} {=} \varnothing$ is the initial (unassembled) state and $\mathrm{y}_{v_K} = \mathrm{y}_\mathrm{d}$ is the goal (fully assembled) state. Each transition from $\mathrm{y}_{v_k}$ to $\mathrm{y}_{v_{k+1}}$ corresponds to a feasible assembly action executed by the robot on the physical platform. The constraints of the original problem are divided between planning and execution: $g_{\text{collision}}$ is enforced by the stability and collision checks applied to each candidate assembly action, and $g_{\text{goal}}$ is satisfied by construction at the terminal node $v_K$, while the dynamics $f_{\text{robot}}$ and $f^{(i)}_{\text{part}}$ are deferred to execution, where the controller of Appendix~\ref{sec:mpc} tracks the planned motions on the physical platform.

\subsection{Technical Assumptions}
Several simplifying assumptions are made throughout this work. All parts are composed of unit cubes, a simplification that constrains grasp-pose enumeration to a tractable set while preserving the essential geometric and kinematic challenges of robotic assembly (Fig.~\ref{fig:pybullet_datasets}). This choice also makes the stability and collision checks of Section~\ref{sec:graph_construction} simpler and more accurate than the corresponding checks under general mesh-based part representations. Three-dimensional models of all parts are assumed available, and target assembly poses are assumed known \textit{a priori}. The robot is equipped with a two-finger gripper, providing two contact points per part; slippage during grasping is neglected. The non-prehensile pushing skill is restricted to planar motions parallel to the supporting surface, and initial part poses are chosen such that at least one feasible grasp exists for every part. The limitations these assumptions impose are discussed in Section~\ref{sec:conclusion}.

\section{Assembly Graph Construction and Assembly Planning}
\label{sec:graph_construction}

Our framework constructs a graph-based abstraction of the assembly process, similar to the representation in \cite{chang_robotic_assembly}, enabling graph search algorithms to generate a feasible assembly sequence $(\mathrm{y}_{v_0}, \dots, \mathrm{y}_{v_K})$ over a discrete planning horizon of length $K$. A transition between nodes $v_k$ and $v_{k+1}$ is considered \textit{feasible} if there exists a control input $\mathrm{u}(t)$, defined over $t \in [t_k, t_{k+1})$ under the selected manipulation skill, such that the aggregate part state evolves from $\mathrm{y}_{v_k}$ to $\mathrm{y}_{v_{k+1}}$ without collision. For each manipulation skill, we design a corresponding motion planning strategy that verifies this condition in simulation. The remainder of this section proceeds in three stages: we first define the two manipulation skills and their motion planners, then construct a candidate graph using cheap, gripper-unaware feasibility tests, and finally refine that graph with gripper-aware evaluation, expanding it with grasp-to-push transitions wherever gripper geometry would otherwise break connectivity.

\subsection{Object Manipulation Skills and Motion Planning}
\label{sec:object_manipulation_skills}

We consider two manipulation skills, each treating the gripper and a single manipulated part as a rigid-body system: prehensile manipulation (grasping) and non-prehensile manipulation (two-contact pushing), described in detail in Appendices~\ref{sec:grasping} and~\ref{sec:pushing}, respectively. Given two poses ${\mathrm{y}'}^{(i)}$ and $\mathrm{y}^{(i)}$ of part $i$, each skill is paired with a motion planner that computes a collision-free path transferring the part between the two poses while maintaining the required contact configuration.

For grasp-based manipulation, we follow the \textit{assembly-by-disassembly} principle~\cite{https://doi.org/10.1111/cgf.142660}: a feasible disassembly path is computed in simulation and then reversed to obtain the assembly path. We first sample a candidate perturbation $\Delta X_{\text{init}} \in \mathbb{R}^6$, then solve a quadratic program (QP) that projects it onto the closest non-penetrating rigid-body motion while maximizing separation from the remaining subassembly~\cite{594555}:
\begin{align} \label{eq:qp_planning}
  &\min_{\Delta X \in \mathbb R^6} \, - \sum_{j=1}^n C_{a,j} \, \Delta X + \rho \|\Delta X - \Delta X_{\text{init}}\|^2 \\
  &\begin{aligned}
    \text{s.t.} \quad
    & C_{a,j} \, \Delta X \geq 0, && j \in \{1, \dots, n\}, \nonumber
  \end{aligned}
\end{align}
where $n$ is the number of contacts between the manipulated part and the remaining subassembly, $C_a = (C_{a,1}, \dots, C_{a,n})^\top \in \mathbb{R}^{n \times 6}$ is the contact matrix whose $j$-th row is $\mathbf{n}_j^\top J_j$, with $\mathbf{n}_j$ the outward contact normal at the $j$-th contact, and
\begin{equation}
    J_j = \begin{pmatrix} I & -[\mathbf{p}_j - \mathbf{p}_{\text{com}}]_\times \end{pmatrix} \in \mathbb{R}^{3 \times 6}
\end{equation}
is the Jacobian relating the infinitesimal rigid-body motion $\Delta X \in \mathbb{R}^6$ of the part to the induced velocity at the $j$-th contact point $\mathbf{p}_j$. Here $\mathbf{p}_{\text{com}}$ is the part's center of mass and $[\cdot]_\times$ denotes the skew-symmetric matrix operator, so that $[\mathbf{a}]_\times \mathbf{b} = \mathbf{a} \times \mathbf{b}$ for any $\mathbf{a}, \mathbf{b} \in \mathbb{R}^3$. Each constraint $C_{a,j} \Delta X \geq 0$ thus requires the motion at contact $j$ to have a non-negative component along the outward normal, i.e., to separate from rather than penetrate the contacting part.

In~\eqref{eq:qp_planning}, the linear term drives the motion to increase clearance at every active contact, and the constraints ensure the resulting motion does not penetrate the subassembly. Since these two typically admit many distinct motions, the quadratic term---weighted by the regularization parameter $\rho > 0$ (set to $\rho = 1$ in our implementation)---selects among them by keeping the solution close to $\Delta X_{\text{init}}$, which thus acts as a randomly drawn search direction. 
The resulting $\Delta X$ advances the part by one simulation step. The QP is then re-solved at each subsequent step---with the contact set and $C_a$ updated to the part's new pose, but against the same $\Delta X_{\text{init}}$, so that successive steps follow a consistent direction of escape---until the part achieves sufficient clearance from the subassembly. If the QP admits no solution other than the trivial $\Delta X = 0$, the current direction offers no feasible progress; $\Delta X_{\text{init}}$ is then resampled and the process continues from the part's current pose.

Once separated, a sampling-based motion planner---a Rapidly-exploring Random Tree (RRT) in our implementation---relocates the part through open space to its final disassembled configuration, completing the disassembly path.\footnote{Because the disassembly step begins in close contact with multiple parts, applying a sampling-based planner directly would struggle to find collision-free states for the part within the subassembly. We therefore use the QP formulation to first achieve sufficient clearance, after which sampling-based path planning completes the motion.}

For pushing-based manipulation, we first sample an intermediate pose $\bar{\mathrm{y}}^{(i)} = (\bar{\mathrm{p}}^{(i)}, \bar{\mathrm{q}}^{(i)})$ near the target assembly pose $\mathrm{y}_\mathrm{d}^{(i)} = (\mathrm{p}_\mathrm{d}^{(i)}, \mathrm{q}_\mathrm{d}^{(i)})$, from which the part will be pushed into place. Since pushing induces only planar translation, we construct $\bar{\mathrm{y}}^{(i)}$ as
\begin{subequations}
\begin{align}
    \bar{\mathrm{p}}^{(i)} &= \mathrm{p}_\mathrm{d}^{(i)} 
    + \begin{pmatrix} \Delta x & \Delta y & 0 \end{pmatrix}, \\
    \bar{\mathrm{q}}^{(i)} &= \mathrm{q}_\mathrm{d}^{(i)},
\end{align}
\end{subequations}
where $(\Delta x, \Delta y) \in \mathbb{R}^2$ is a planar offset whose components are each sampled uniformly from $[-1.5\,w_{\mathrm c},\, 1.5\,w_{\mathrm c}]$, with $w_{\mathrm c}$ the edge length of a unit cube, so that $\bar{\mathrm y}^{(i)}$ and $\mathrm y_{\mathrm d}^{(i)}$ differ only by a planar translation. We then verify four conditions: that the part is stable at $\bar{\mathrm{y}}^{(i)}$, verified using \eqref{eq:stability_lp}, that it is graspable there by a collision-free gripper pose, that the robot can establish the required two-point contact configuration for pushing, and that a straight-line pushing path exists from $\bar{\mathrm{y}}^{(i)}$ to $\mathrm{y}_\mathrm{d}^{(i)}$ without collision. If all four are satisfied, the full assembly path is constructed by combining this pushing path with a grasp-based path that transports the part to $\bar{\mathrm{y}}^{(i)}$.\footnote{We restrict the pushing skill to planar translation, without accompanying in-plane rotation, since unit-cube parts have discrete, axis-aligned target orientations that can typically be reached without a separate rotational pushing step. This simplification is not fundamental to the framework: pushing with simultaneous translation and rotation has been studied extensively (e.g., \cite{219923}), and integrating such methods would allow the framework to generalize to parts and target poses requiring in-plane reorientation during pushing.}

\subsection{Assembly Graph Pre-Generation}
\label{sec:graph_pre_generation}
Graph construction begins by registering all structurally stable part combinations as nodes in $\mathbb{V}$, enumerated from the known assembly poses of individual parts. For a subassembly comprising parts $k \in \{1, \ldots, M\}$, structural stability is verified by checking whether contact forces satisfying Coulomb friction can simultaneously balance every part.

Let $\mathcal C$ denote the set of all unique contacts in the subassembly, identified using the contact detection of PyBullet~\cite{pybullet} in our implementation. Contacts are partitioned into two subsets based on the orientation of their normals relative to the gravity direction $\hat{\mathbf{g}}$:
\begin{equation}
\mathcal{C}_b = \bigl\{ i \in \mathcal{C} : \mathbf{n}_i \cdot \hat{\mathbf{g}} < -\varepsilon \bigr\}, \qquad
\mathcal{C}_s = \mathcal{C} \setminus \mathcal{C}_b,
\end{equation}
where $\mathbf{n}_i$ is the contact normal and $\varepsilon > 0$ is a threshold. Contacts in $\mathcal{C}_b$ have upward-facing normals (opposing gravity), corresponding to the bottom surface of a part resting on a support; friction at these contacts resists lateral sliding. Contacts in $\mathcal{C}_s$ (side and top contacts) are modeled as frictionless, a conservative choice that attributes stability only to contacts where friction is reliably available.

The contact force at contact $i \in \mathcal{C}$ is represented as
\begin{equation}
\mathbf{f}_i = \lambda_i \mathbf{n}_i + \tau_{1,i} \mathbf{t}_{1,i} + \tau_{2,i} \mathbf{t}_{2,i},
\end{equation}
where $\lambda_i \geq 0$ is the normal-force magnitude, $\mathbf{t}_{1,i}, \mathbf{t}_{2,i}$ are unit tangent vectors orthogonal to $\mathbf{n}_i$ and to each other, and $\tau_{1,i} = \tau_{2,i} = 0$ for all $i \in \mathcal{C}_s$. Static equilibrium of each part $k$ requires
\begin{subequations} \label{eq:static_equilibrium_stability}
\begin{align}
\sum_{i \in \mathcal{C}_k} \sigma_i^{(k)} \mathbf{f}_i + m_k \mathbf{g} &= \mathbf{0}, \quad k = 1, \ldots, M, \\
\sum_{i \in \mathcal{C}_k} \sigma_i^{(k)} \bigl(\mathbf{p}_i - \mathbf{p}_{\mathrm{com}}^{(k)}\bigr) \times \mathbf{f}_i &= \mathbf{0}, \quad k = 1, \ldots, M,
\end{align}
\end{subequations}
where $\mathcal{C}_k \subseteq \mathcal{C}$ is the set of contacts involving part $k$, $m_k$ is the mass of part $k$, $\mathbf{p}_{\mathrm{com}}^{(k)}$ is its center of mass, and $\sigma_i^{(k)} \in \{+1, -1\}$ enforces Newton's third law: if $\mathbf{n}_i$ is defined as the inward normal of part $k$ at contact $i$, then $\sigma_i^{(k)} = +1$ and $\sigma_i^{(k')} = -1$ for the contacting part $k'$. Stacking the per-part equations~\eqref{eq:static_equilibrium_stability} yields a single linear system $A\mathbf{x} = \mathbf{b}$ over the global variable vector $\mathbf{x} = (\boldsymbol{\lambda}, \boldsymbol{\tau}_1, \boldsymbol{\tau}_2)$, which collects all normal forces $\boldsymbol{\lambda} \in \mathbb{R}^{|\mathcal{C}|}$ and tangential forces $\boldsymbol{\tau}_1, \boldsymbol{\tau}_2 \in \mathbb{R}^{|\mathcal{C}_b|}$. Structural stability is then determined by solving the linear feasibility program
\begin{align}
\text{find} \quad & \mathbf{x} \nonumber \\
\text{s.t.} \quad & A\mathbf{x} = \mathbf{b}, \nonumber \\
& \lambda_i \geq 0, \quad \forall\, i \in \mathcal{C}, \nonumber \\
& \lvert \tau_{1,i} \rvert \leq \mu \lambda_i, \quad \lvert \tau_{2,i} \rvert \leq \mu \lambda_i, \quad \forall\, i \in \mathcal{C}_b, \label{eq:stability_lp}
\end{align}
where $\mu \geq 0$ is the Coulomb friction coefficient (set to $\mu = 0.5$ in our implementation). The friction-cone inequalities $\lvert \tau \rvert \leq \mu \lambda$ are each enforced as two linear half-planes, preserving the LP structure. The subassembly is structurally stable if and only if~\eqref{eq:stability_lp} is feasible; otherwise no admissible contact-force distribution can balance gravity.

Feasibility of each edge $(v', v)$ is evaluated by checking two conditions: that $v$ contains exactly one additional part relative to $v'$, and that this part can be dislocated from the subassembly. Gripper geometry is not considered at this stage, which is what makes these tests inexpensive enough to apply to every candidate edge. The dislocation condition is assessed via the feasibility problem underlying~\eqref{eq:qp_planning}, checking for the existence of a nonzero $\Delta X$ satisfying the constraints $C_{a,j}\Delta X \geq 0$, $j \in \{1, \ldots, n\}$; such a solution indicates the part is dislocatable, though not necessarily disassemblable through a full collision-free path.

These two steps yield a candidate graph $(\mathbb{V}, \mathbb{E})$ satisfying the necessary requirements for valid assembly. Nodes unreachable from the initial configuration or with no path to the goal are then removed.

\subsection{Assembly Graph Refinement and Expansion}
\label{sec:graph_refinement}
Once the candidate graph $(\mathbb V, \mathbb E)$ is computed, we search for a minimum-weight path from $v_0$ to $v_K$ under the heuristic edge weight~\eqref{eq:edge_weight}. Each edge along this path then undergoes high-fidelity feasibility evaluation of the disassembly process, following the assembly-by-disassembly principle and using the grasp-based manipulation strategy described in Section~\ref{sec:object_manipulation_skills}: we verify that the target part can be grasped and removed from the subassembly without collision by solving \eqref{eq:qp_planning}, now with contact points identified between the combined gripper--part system and the remaining parts of the subassembly. If any edge along the path fails this evaluation, it is removed from $\mathbb{E}$ and a new candidate path is selected; this process repeats until a path from $v_0$ to $v_K$ is found whose edges all pass high-fidelity evaluation.

In practice, the gripper introduces additional collision constraints that can prevent a valid grasp even when the part is kinematically disassemblable without the gripper---edge $(v_6, v_7)$ in the soma cube example of Fig.~\ref{fig:assembly_sequence_planning} illustrates such a case. Since the pre-generated graph may contain few alternative paths, removing such edges can disconnect $v_0$ from $v_K$ altogether. When this occurs, we recover feasibility by expanding the graph with intermediate nodes and edges that combine grasping and pushing, using the pushing-based manipulation strategy of Section~\ref{sec:object_manipulation_skills}.

Specifically, suppose edge $(v', v)$ is pre-generation feasible, where $\mathcal{P}(v) = \mathcal{P}(v') \cup \{i\}$, but the gripper cannot grasp part $i$ during the disassembly step for the transition from $v$ to $v'$. In this case, we sample a candidate intermediate pose $\bar{\mathrm{y}}^{(i)}$ and check the same four conditions defining the pushing skill. If all four hold, we introduce a new node $\bar{v}$---whose state $\bar{\mathrm{y}}_{\bar{v}}$ matches $\mathrm{y}_v$ except that part $i$ is placed at $\bar{\mathrm{y}}^{(i)}$---and add two edges to $\mathbb{E}$: $(v', \bar{v})$, representing grasping part $i$ and transporting it to $\bar{\mathrm{y}}^{(i)}$, and $(\bar{v}, v)$, representing pushing it from $\bar{\mathrm{y}}^{(i)}$ to $\mathrm{y}_\mathrm{d}^{(i)}$. Repeating this procedure across all such edges yields a graph that captures feasible transitions from the initial configuration $\mathrm{y}_{v_0}$ to the goal $\mathrm{y}_{v_K}$.

\section{Learned Sequence Planning} \label{sec:learning_model} \label{sec:gnn_sequence_planning}
The principal computational bottlenecks in assembly graph construction are the pre-feasibility checking of the full lattice and the high-fidelity evaluation of candidate edges that turn out to be infeasible during sequence search. We address both with a GNN that prioritizes candidate sequences at the graph level. The GNN operates on the unconstrained graph, so it prioritizes sequences before the pre-assembly graph is built and thereby also avoids enumerating parts of it that no promising sequence visits. The GNN serves only to guide candidate generation, while all final plans remain verified by the procedures in Section~\ref{sec:graph_construction}.

\subsection{Graph Formulation and Architecture}
We build our sequence planner on the graph formulation of S2A~\cite{chang_robotic_assembly}, which scores assembly actions with a GNN on the unconstrained graph $\bar G=(\bar{\mathbb V},\bar{\mathbb E})$, whose nodes are all $2^M$ subsets of parts and whose edges are all $M\cdot 2^{M-1}$ admissible assembly actions, each adding a single part. Operating on $\bar G$ allows the GNN to prioritize sequences before assembly graph pre-generation, when the feasibility of nodes and edges is not yet known. Our GNN, parameterized by $\theta$, takes $\bar G$ as input and outputs an \emph{edge score} $s_\theta(v',v)\in(0,1)$ for every edge $(v',v)\in\bar{\mathbb E}$. The edge score is trained to be high when the corresponding assembly action is locally feasible and leads to a subassembly from which the goal node $v_K$ can still be reached, and low otherwise. An edge is \emph{locally feasible} if both $v'$ and $v$ are structurally stable under~\eqref{eq:stability_lp} and the added part can be removed from $v$ without collision by solving~\eqref{eq:qp_planning}, with contacts taken between the part alone and the remaining subassembly rather than the gripper--part system of Section~\ref{sec:graph_refinement}.\footnote{We use \emph{edge score} rather than \emph{action score} to emphasize that $s_\theta$ is never executed by the robot; it only ranks candidates for subsequent verification.}

\begin{figure}[t]
    \centering
    \includegraphics[width=\linewidth]{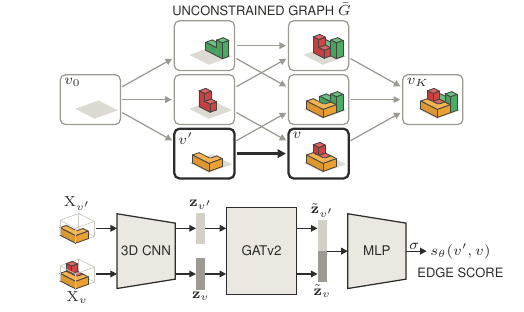}
    \caption{Network architecture for sequence planning, shown for a three-part target assembly. A shared 3D CNN encodes each occupancy grid $\mathrm X_v$ into $\mathbf z_v$, GATv2 layers update it to $\tilde{\mathbf z}_v$ along the edges of $\bar G$, and an MLP with a sigmoid maps $[\tilde{\mathbf z}_{v'},\tilde{\mathbf z}_v]$ to the edge score $s_\theta(v',v)$.}
    \label{fig:gnn_design}
\end{figure}

As illustrated in Fig.~\ref{fig:gnn_design}, our GNN consists of a 3D convolutional neural network (CNN), GATv2~\cite{brody2022how} layers, and a multi-layer perceptron (MLP). Each GATv2 layer updates the feature vector of every node by message passing along the directed edges of $\bar G$, in which the node aggregates attention-weighted feature vectors from its predecessors, i.e., the subsets with one part fewer. This message passing requires an initial feature vector $\mathbf z_v\in\mathbb R^{d}$ at each node $v$, which the CNN computes from the parts of that node and the GATv2 layers update to $\tilde{\mathbf z}_v\in\mathbb R^{d}$. For each edge $(v',v)$, the MLP maps the concatenated features $[\tilde{\mathbf z}_{v'},\tilde{\mathbf z}_v]$ of the source node $v'$ and the resulting node $v$ to a scalar logit $h_\theta(v',v)$, and a sigmoid yields the edge score $s_\theta(v',v)=\sigma(h_\theta(v',v))$.

For the edge scores to reflect geometric interference between parts, $\mathbf z_v$ must describe the shape formed by the parts of $v$ at their target assembly poses. The CNN receives this shape as a binary occupancy grid $\mathrm X_v\in\{0,1\}^{N_x\times N_y\times N_z}$ that covers the bounding box of the target assembly, with one voxel per unit cube, so its dimensions vary with the target assembly. A voxel equals 1 if it is occupied by a part of $v$ at its target assembly pose and 0 otherwise. Since all parts are composed of unit cubes, this grid introduces no discretization error, and it is obtained for all $2^M$ nodes from the precomputed grids of the $M$ parts by an element-wise union, rather than by sampling a separate point cloud for each node. Whereas S2A flattens this grid into a vector of fixed length, our CNN applies adaptive average pooling before projecting to $\mathbf z_v$, so that a single model can be trained on target assemblies with different grid sizes. The CNN is shared across nodes and trained jointly with the GATv2 layers and the MLP.

\subsection{Training}
Rather than training with reinforcement learning as in S2A, we supervise the model with labels obtained by evaluating every edge of $\bar G$ for each training assembly, without gripper geometry.
Let $F(v',v)\in\{0,1\}$ indicate local feasibility. Let $R(v)\in\{0,1\}$ indicate goal reachability, i.e., whether the goal node $v_K$ can be reached from $v$ through edges with $F=1$. Following the delayed reward assignment strategy of S2A, though realized here as a supervision target rather than a reward, we define the binary label $\ell(v',v) = F(v',v)\,R(v)$, which vanishes even for locally feasible edges that lead to a dead end, i.e., a node with $R(v)=0$. Such a dead end arises, for example, when a part is itself feasible to assemble but obstructs the assembly motion of a part placed later in the sequence.

Omitting the gripper makes this labeling substantially cheaper, since it avoids searching over candidate grasp poses and checking gripper--subassembly collisions at every edge of $\bar G$: in our experiments, gripper-unaware edge evaluations average 0.01, 3.6, and 0.31~s on the soma cube, house, and tower sets, against 9.0, 24.8, and 4.8~s with the gripper (Table~\ref{tab:graph_reduction}). It is also a reliable target: edges feasible without the gripper typically remain feasible once the gripper is included, and the exceptions are caught when candidate sequences are verified at inference.

The model is trained with a binary cross-entropy (BCE) loss between the edge scores $s_\theta(v',v)$ and the labels $\ell(v',v)$, 
\begin{equation*}
\mathcal{L}_{\mathrm{BCE}}(v',v)=-\bigl[\ell\log s_\theta+(1-\ell)\log(1-s_\theta)\bigr],
\end{equation*}
where the argument $(v',v)$ of $\ell$ and $s_\theta$ is omitted for brevity; this term fits the score of each edge independently. When positive labels are rare, however, BCE can be made small by assigning uniformly low scores, without separating positive from negative edges at any given node. Since the search chooses among the edges available at a given node, we follow combined regression and ranking~\cite{10.1145/1835804.1835928} and add a pairwise margin ranking loss that compares a positive edge $(v',v^+)$ and a negative edge $(v',v^-)$ from the same source node, with $\ell(v',v^+)=1$ and $\ell(v',v^-)=0$:
\begin{equation*}
\mathcal{L}_{\mathrm{rank}}(v',v^+,v^-)=\max\bigl(0,\,1-h_\theta(v',v^+)+h_\theta(v',v^-)\bigr),
\end{equation*}
which vanishes once the positive logit exceeds the negative one by at least the unit margin. We formulate this loss on the logits rather than the scores, since a fixed margin is meaningful on the unbounded logit scale but not once the sigmoid saturates.

$\mathcal{L}_{\mathrm{BCE}}$ is averaged over all edges. $\mathcal{L}_{\mathrm{rank}}$ is averaged hierarchically: over pairs within each source node containing both labels, then over such nodes within each graph, and finally over graphs, so that every graph contributes equally regardless of its size; a graph containing no such node contributes zero ranking penalty. The training objective is the unweighted sum of the two losses.

\subsection{Inference} \label{sec:gnn_inference}
At inference, the model generates $N_{\mathrm c}$ candidate assembly sequences from the edge scores. S2A obtains them by beam search, which keeps the $N_{\mathrm c}$ best partial sequences across all nodes at a given part count and, for $N_{\mathrm c}=1$, greedily selects the highest-scoring edge at each step. Since pruned partial sequences are never revisited, each selection must be made on the information available at that step, so the score of an edge has to anticipate whether the sequence it begins can still reach $v_K$. The goal reachability label trains the model toward exactly this, but any learned score is only an approximation of $R(v)$, so an edge from which the goal is unreachable may still be scored highly. Under beam search the consequence is irreversible: the partial sequences pruned in favor of such an edge cannot be recovered once discarded.

Our model is subject to the same approximation error; what differs is its consequence. We instead score complete sequences rather than selecting edges step by step: a sequence through a dead end is penalized by the low score of the infeasible edge it must later contain, and a mis-scored edge shifts a sequence's rank rather than eliminating it. Assigning each edge the cost $-\log s_\theta(v',v) + \beta\, w(v',v)$, with $\beta = 0.1$ within the full framework and $w$ the heuristic placement weight of~\eqref{eq:edge_weight}, we extract the $N_c$ shortest paths from $v_0$ to $v_K$. Without the weight term ($\beta = 0$), minimizing this additive cost is equivalent to maximizing the product of edge scores along the sequence; the weight term biases the ranking toward sequences with easier placements.

Because every edge adds exactly one part and all edge scores are computed in advance, these paths are obtained by dynamic programming in a single pass: nodes are processed in order of increasing part count $|\mathcal{P}(v)|$, which is a topological order of $\bar G$, so every predecessor of a node is final before the node is reached. Each node keeps the $N_{\mathrm c}$ shortest partial paths ending at it, formed by extending those of its predecessors, and the list retained at $v_K$ is therefore exactly the $N_{\mathrm c}$ lowest-cost complete sequences. The search forms $O(N_{\mathrm c}|\bar{\mathbb E}|)$ partial paths in total, whereas beam search forms $O(N_{\mathrm c}M^2)$ partial sequences, extending at most $N_{\mathrm c}$ of them by up to $M$ edges at each of the $M$ part counts. Since computing the edge scores already takes time linear in $|\bar{\mathbb E}|$, the shortest path search does not change the order of the overall cost for a fixed $N_{\mathrm c}$.

The $N_{\mathrm c}$ candidates are then verified in order of increasing path cost, using the stability, disassembly, and gripper-aware planning procedures of Section~\ref{sec:graph_construction}, including grasp-to-push recovery when needed. If no candidate yields a verified solution, the planner falls back to the graph search of that section, reusing the checks and trajectories already computed.

\section{Experiments} \label{sec:experiments}

\begin{algorithm}[t]
\caption{Assembly Sequence Discovery}
\label{alg:assembly_sequence_discovery}
\SetKwProg{Fn}{Function}{:}{}
\SetKwFunction{Verify}{VerifyPath}
\SetKw{KwContinue}{continue}
\KwIn{3D part models and target assembly poses $\{\mathrm{y}_\mathrm{d}^{(i)}\}_{i=1}^{M}$}
\KwOut{Assembly sequence $(\mathrm{y}_{v_0}, \dots, \mathrm{y}_{v_K})$ with collision-free robot motions}
Compute grasp poses $\mathbb{G}_i$ for all parts; $G \gets \emptyset$; cache $\mathcal{H} \gets \emptyset$\;
\tcp{\footnotesize Learned prioritization (Sec.~\ref{sec:gnn_sequence_planning})}
Score all edges of $\bar G$ with the GNN; extract the $N_{\mathrm c}$ lowest-cost sequences $\mathcal{S}_1,\dots,\mathcal{S}_{N_{\mathrm c}}$ from $v_0$ to $v_K$ under costs $-\log s_\theta + \beta w$ (Sec.~\ref{sec:gnn_inference})\;
\For{$n \gets 1$ \KwTo $N_{\mathrm c}$}{
    \lIf{\Verify{$\mathcal{S}_n$}}{\Return{path in $G$}}
}
\tcp{\footnotesize Fallback: exhaustive search (Sec.~\ref{sec:graph_construction})}
Build $G_\mathrm{p}$ by stability and dislocation tests, excluding edges infeasible in $\mathcal{H}$\;
\While{$G$ has no path from $v_0$ to $v_K$}{
    Select a minimum-weight candidate sequence $\mathcal{S}$ in $G_\mathrm{p}$\;
    \lIf{\Verify{$\mathcal{S}$}}{\Return{path in $G$}}
    Update $G_\mathrm{p}$ from $\mathcal{H}$\;
}
\Return{path in $G$ from $\mathrm{y}_{v_0}$ to $\mathrm{y}_{v_K}$}
\BlankLine
\Fn{\Verify{$\mathcal{S}$}}{
    \ForEach{edge $(v',v)$ in $\mathcal{S}$ adding part $i$}{
        \lIf{$(v',v)$ infeasible in $\mathcal{H}$}{\Return{$\mathrm{False}$}}
        \lIf{$(v',v)$ verified in $\mathcal{H}$}{restore edges to $G$; \KwContinue}
        \tcp{\footnotesize Pre-feasibility tests (Sec.~\ref{sec:graph_pre_generation})}
        \lIf{$v$ is unstable under~\eqref{eq:stability_lp}}{mark $(v',v)$ infeasible in $\mathcal{H}$; \Return{$\mathrm{False}$}}
        \lIf{no nonzero $\Delta X$ satisfies the constraints of~\eqref{eq:qp_planning} for part $i$ in $v$}{mark $(v',v)$ infeasible in $\mathcal{H}$; \Return{$\mathrm{False}$}}
        \tcp{\footnotesize High-fidelity evaluation (Sec.~\ref{sec:graph_refinement})}
        \lIf{a grasp-based disassembly trajectory exists}{add $(v',v)$ to $G$}
        \lElseIf{no grasp exists and some sampled $\bar{\mathrm{y}}^{(i)}$ meets the four pushing conditions}{add $\bar v$, $(v',\bar v)$, $(\bar v,v)$ to $G$}
        \lElse{mark $(v',v)$ infeasible in $\mathcal{H}$; \Return{$\mathrm{False}$}}
        Record the outcome in $\mathcal{H}$\;
    }
    \Return{$\mathrm{True}$}
}
\end{algorithm}

\subsection{Algorithm Implementation} \label{sec:algorithm_implementation}
The assembly sequence discovery procedure is summarized in Algorithm~\ref{alg:assembly_sequence_discovery} and proceeds in three phases. In the precomputation phase, feasible grasping poses are computed for each part. In the prioritization phase, the GNN scores every edge of the unconstrained graph $\bar G$, and the $N_{\mathrm c}$ lowest-cost sequences from $v_0$ to $v_K$ are extracted by dynamic programming (Section~\ref{sec:gnn_sequence_planning}); each is then verified in order of increasing cost.

Verification subjects every edge of a candidate sequence to high-fidelity feasibility evaluation, which yields one of three outcomes. If a collision-free grasp-based disassembly trajectory exists, the corresponding edge is added to the assembly graph $G$. If no valid grasp exists for the target part, intermediate part poses are sampled as in Section~\ref{sec:object_manipulation_skills}, and $G$ is expanded with a grasp-to-push transition if one of them admits both a valid grasp and a collision-free push to the target (Section~\ref{sec:graph_refinement}). Otherwise the candidate is marked invalid and the next one is taken up. In our implementation, the first check---whether a collision-free grasp-based disassembly trajectory exists---is itself split into two stages: we first assess the (part-only) disassemblability of the target part without the gripper, then with the gripper, so that parts which are dislocatable but not disassemblable are filtered out before the more expensive gripper-inclusive disassembly trajectory is computed.

If no candidate is verified, the algorithm falls back to exhaustive search. The pre-assembly graph $G_\mathrm{p}$ is constructed by enumerating structurally stable subassemblies and evaluating geometric edge feasibility via the dislocation test (Section~\ref{sec:graph_pre_generation}), without considering gripper geometry, and candidate paths drawn from $G_\mathrm{p}$ are verified by the same procedure. Edges already evaluated during prioritization are not re-evaluated, and those found infeasible are excluded from $G_\mathrm{p}$ and from the paths it yields. In either phase, the procedure returns as soon as $G$ contains a complete path from the initial to the goal configuration.

\subsection{Experimental Setup}

\subsubsection{Robotic Platform}
The experimental platform consists of a Universal Robots UR10e manipulator equipped with an OnRobot RG6 two-finger gripper, an ATI Gamma SI-65-5 force/torque sensor, and a Zivid~2 structured-light 3D camera mounted on the manipulator (see Fig.~\ref{fig:setup_labeled}). All software runs on a desktop PC with an Intel Core i9-14900K CPU and an NVIDIA GeForce RTX 4090 GPU.

\subsubsection{Assembly Sets}
\begin{figure}[t]
    \centering
    \subfigure[]{
        \includegraphics[trim=8cm 6.5cm 9cm 5.5cm, clip=true, height=2cm]{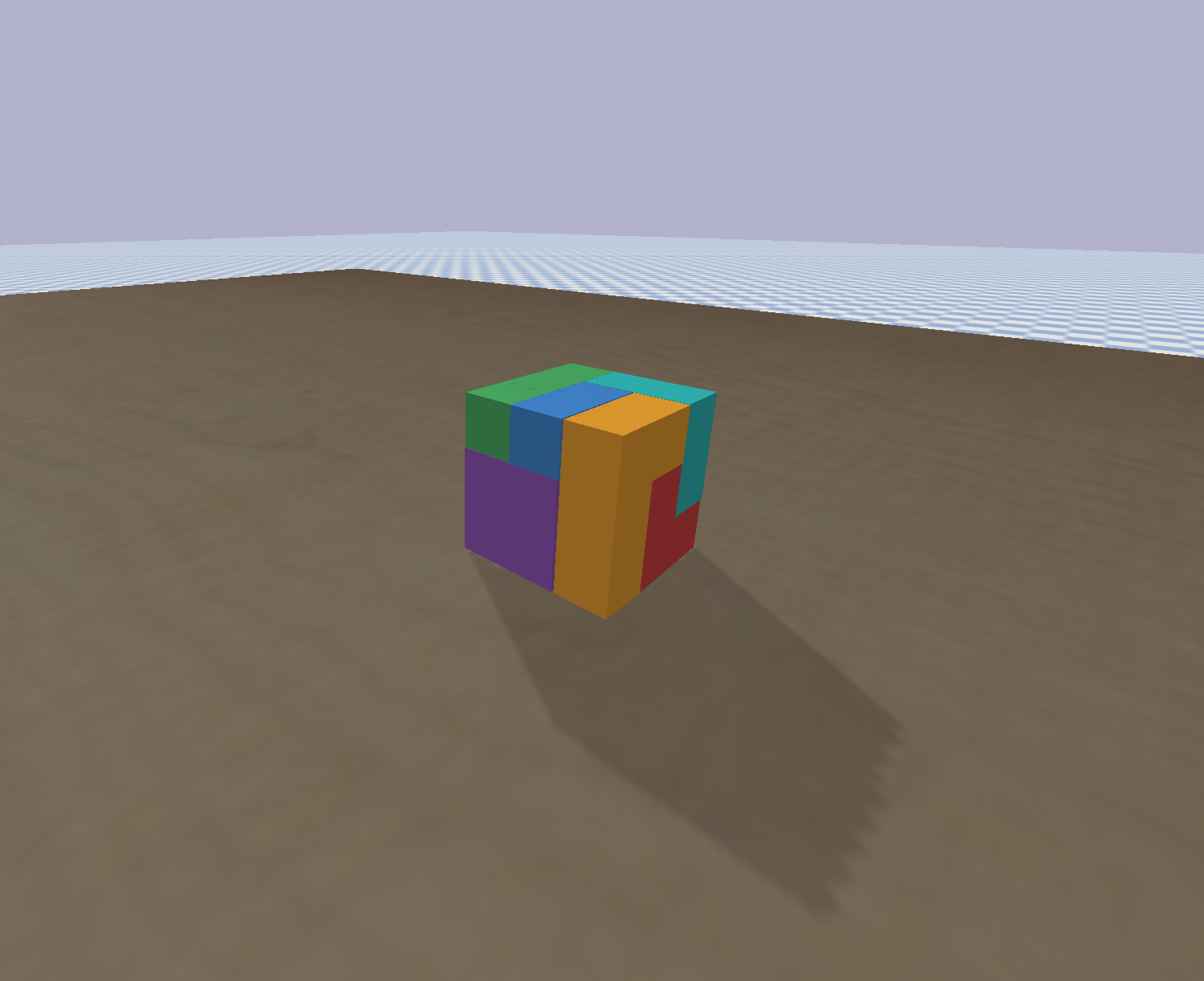}
        \label{fig:pybullet_soma_cube}
    }\!\!\!\!
    \subfigure[]{
        \includegraphics[trim=1.5cm 1.5cm 1.7cm 1.2cm, clip=true, height=3.6cm]{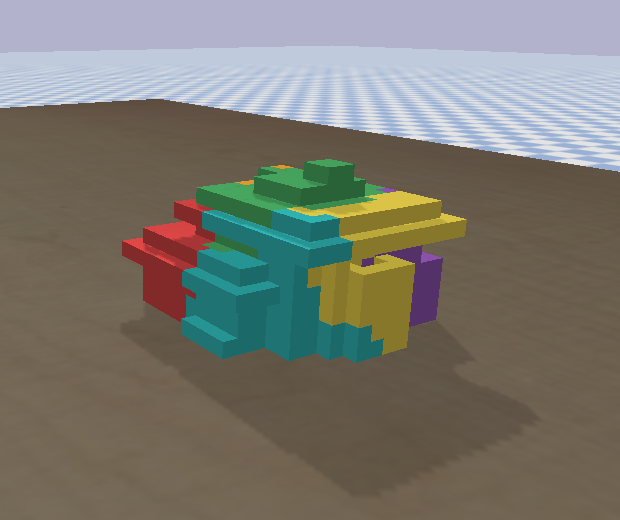}
        \label{fig:pybullet_house}
    }\!\!\!\!
    \subfigure[]{
        \includegraphics[trim=2.5cm 3cm 4cm 1.5cm, clip=true, height=3.6cm]{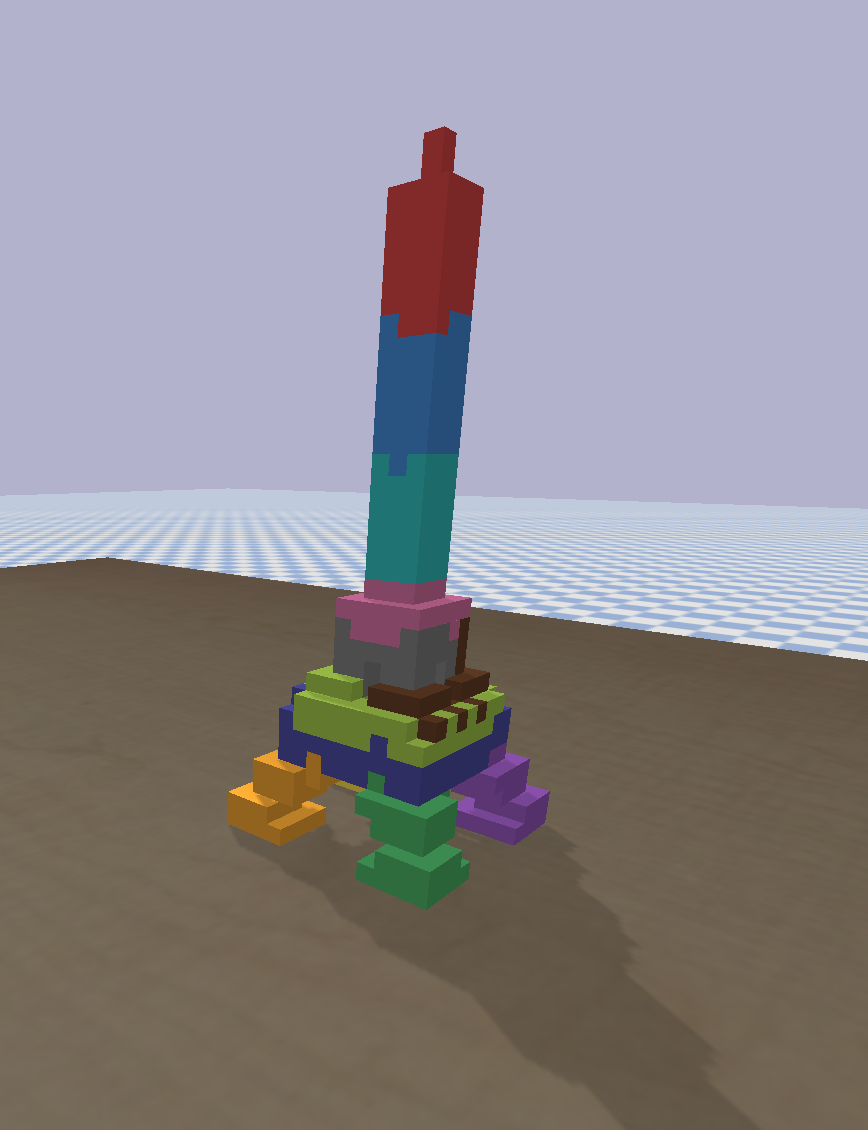}
        \label{fig:pybullet_tower}
    }    
    \caption{Assembly sets used  in the full framework experiments: (a) soma cube, (b) house, and (c) tower.}
    \label{fig:pybullet_datasets}
\end{figure}

Fig.~\ref{fig:pybullet_datasets} illustrates the three categories of assembly sets used in the simulation studies. Each instance is generated by partitioning the unit cubes composing a target structure into a set of multi-cube parts through randomized clustering: for the soma cube and house structures, cubes are clustered based on spatial proximity, while for the tower structure, cubes are clustered by height. As a result, although all instances within a category assemble into the same overall structure, the specific part decompositions differ across instances, yielding geometrically diverse parts even for a fixed target shape. Soma cube and house instances consist of exactly 7 parts each, and tower instances of 12 or 13 parts, with eight instances per category. Of these, two soma cube instances and one tower instance are fabricated via 3D printing and used to validate the framework on the physical robot platform.\footnote{We restrict our physical experiments to the soma cube and tower assembly sets, as the house set contains parts too large to print without warping.}

\subsubsection{Implementation Details}
\begin{figure*}
    \centering
    \subfigure[]{
    \includegraphics[width=0.20\linewidth]{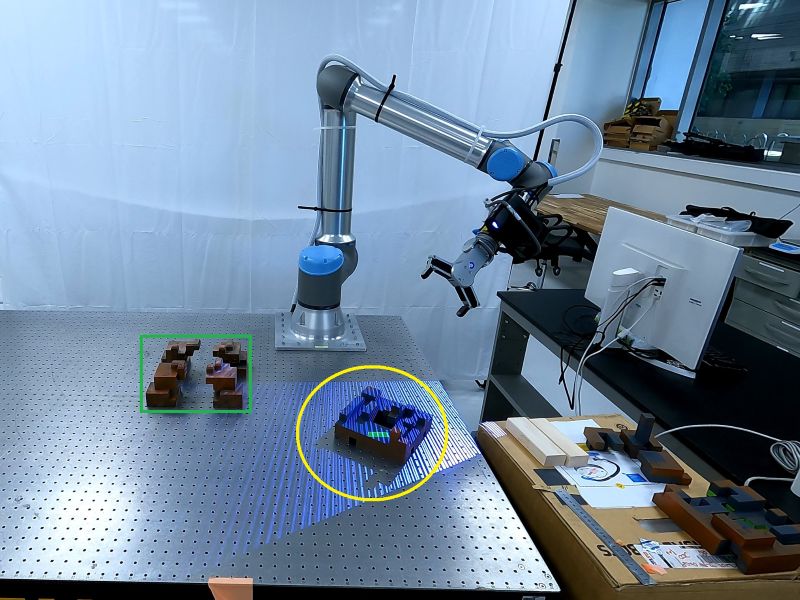}
    ~
    \includegraphics[width=0.20\linewidth]{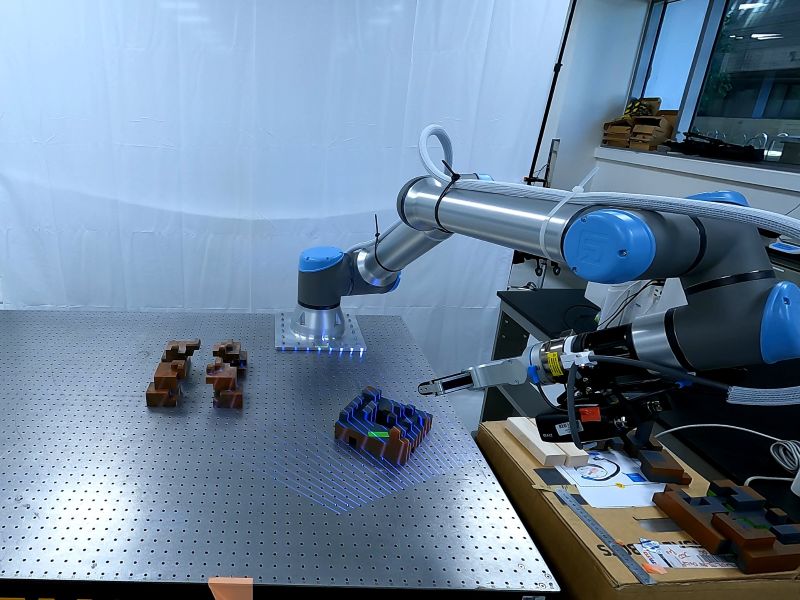}
    ~
    \includegraphics[width=0.20\linewidth]{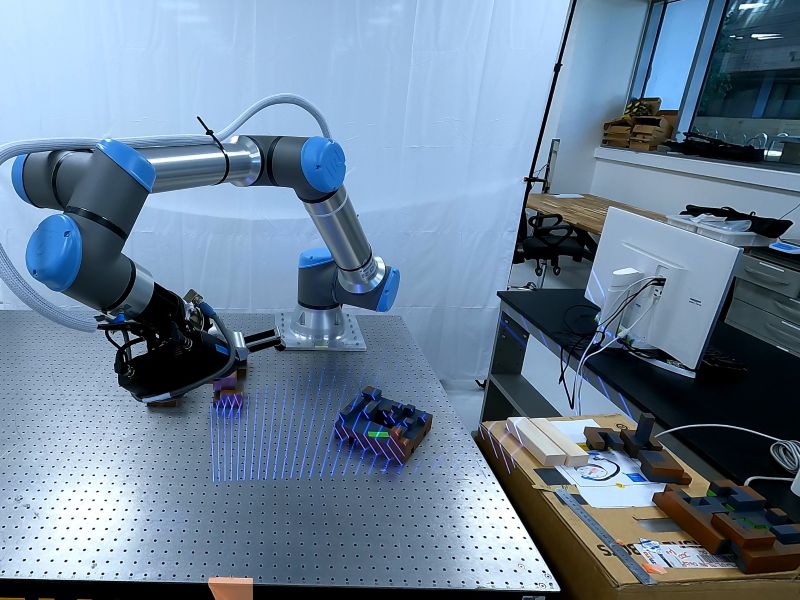}
    }
    ~~
    \subfigure[]{
    \includegraphics[width=0.20\linewidth]{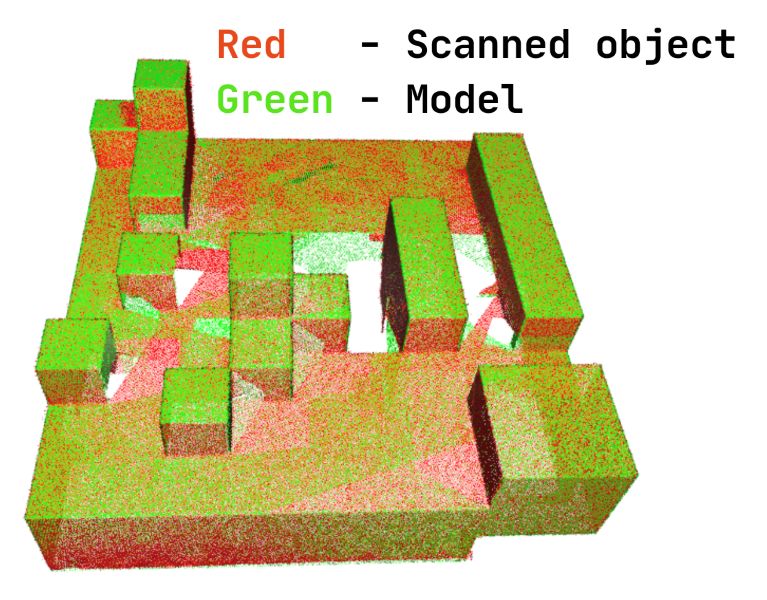}
    }
    \caption{Multi-view scanning for object pose estimation. (a) The robot scans the target part from 3 viewpoints. (b) The resulting point clouds are registered and clustered to extract the target point cloud, which is then aligned with the part's 3D model to estimate its pose.}
    \label{fig:scan_seq}
\end{figure*}

The 3D CNN uses two $3 \times 3 \times 3$ convolutional layers with 16 and 32 output channels and strides of 1 and 2, respectively. Adaptive average pooling to a $2 \times 2 \times 2$ grid is followed by a linear projection to obtain the initial node features with $d=128$. Two GATv2 layers, each with eight attention heads, then update these features while preserving their dimension. The MLP has one hidden layer of width $d$.
The GNN is trained with Adam at a learning rate of $2\times10^{-4}$ and a batch size of 16. The learning rate is halved when the validation loss has not improved for 30 epochs, and training stops once it has not improved for 100 epochs. The checkpoint with the lowest validation loss is used for evaluation. On a single NVIDIA GeForce RTX 4090 GPU, training takes about 18~min per seed.

To steer path selection away from placements that are difficult to execute, each edge $(v',v)$ adding part $i$ is assigned a heuristic weight computed from the contacts between part $i$ at its assembly pose and the parts of $v'$. These contacts are detected in PyBullet by casting short rays outward from the faces of part $i$. The weight is
\begin{equation}
w(v',v) = 10\,\mathbf{1}_{\mathrm{top}} + 2\,\mathbf{1}_{x} + 2\,\mathbf{1}_{y},
\label{eq:edge_weight}
\end{equation}
where $\mathbf{1}_{\mathrm{top}}$ indicates that a part of $v'$ lies on top of part $i$, and $\mathbf{1}_{x}$ and $\mathbf{1}_{y}$ indicate that part $i$ is enclosed by contacts on both of its $\pm x$ or both of its $\pm y$ faces. Contacts on the bottom face of part $i$ are not penalized. The weight thus discourages inserting a part beneath, or between, already assembled parts, and it affects only which feasible path is selected, not feasibility.

Once a feasible assembly sequence and the associated part trajectories are found, the plan is executed on the physical setup. 
A real-time control loop drives the robot along the reference trajectory using a Model Predictive Controller (MPC) implemented with the acados software package~\cite{Verschueren2021} (see Appendix~\ref{sec:mpc} for details). The MPC uses the manipulator's forward kinematics and Jacobian as the system dynamics, takes a target end-effector pose as input, and computes the corresponding joint velocity commands. The force/torque sensor is gravity-compensated following~\cite{zou_approach_2019}, and the contact forces between the grasped part and the existing subassembly are used for force servoing, making small adjustments to the reference trajectory to prevent displacing the subassembly (see Appendix~\ref{sec:ft_admittance} for details).

The pose of each assembly part is estimated by registering the point cloud extracted from its 3D model against the point cloud acquired by the camera, using the Open3D library~\cite{Zhou2018}. As shown in Fig.~\ref{fig:scan_seq}(a), parts are placed within a designated area, marked by a yellow circle, and this region of interest is scanned from multiple viewpoints. The area was selected so that the manipulator can reach and scan it from multiple sides.

Multi-view scanning captures a richer set of geometric features and improves the robustness of pose estimation. The number of scans, $N_{\mathrm v}$, is chosen empirically to balance scanning time, processing time, and object coverage, and depends on the number and geometric complexity of the parts: we use $N_{\mathrm v}=4$ for the soma cube assemblies and $N_{\mathrm v}=3$ for the tower assembly. The point clouds obtained from the $N_{\mathrm v}$ views are first pre-aligned using the robot--camera transformations associated with their respective capture poses, and this initial alignment is then refined via multiway registration. After registration, the table surface is segmented out of the aligned point cloud, and the remaining points are clustered. The resulting clusters are filtered by size---the object cluster must be substantially larger than any noise or outlier cluster---and the surviving cluster is taken as the point cloud of the current target.

The part's 3D model is then aligned to this cluster. The model is initialized at the identity transform---coincident with the manipulator base frame---and Open3D's global registration, followed by local registration, is applied to estimate the rigid transform aligning the model with the cluster. The resulting transform yields the pose of the part in the manipulator base frame, which is used to execute the grasp and drive the MPC-based trajectory described above.

\subsubsection{Baseline Methods and Ablation Studies}
We evaluate three aspects of the proposed framework: (1)~the sequence planning GNN against existing learning-based methods, together with ablations of its model components and search method; (2)~the effectiveness of the hierarchical feasibility-checking scheme, measured by the size of the pre-assembly graph relative to the unconstrained lattice that would be searched without the pre-feasibility checks; and (3)~the reduction in pre-feasibility time and edge evaluations achieved by integrating the GNN into the graph search.

\subsection{Results}
We first present experimental results obtained using the proposed assembly sequence discovery framework (Algorithm~\ref{alg:assembly_sequence_discovery}), followed by a performance analysis of the learned sequence planner and an evaluation of the effectiveness of the hierarchical feasibility-checking scheme.

\begin{figure*}[t]
    \centering
    \includegraphics[width=0.092\linewidth]{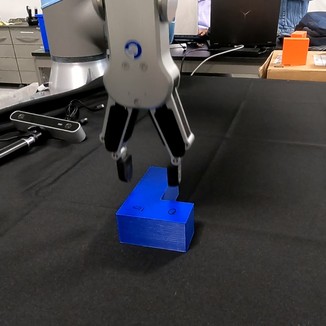}
    \includegraphics[width=0.092\linewidth]{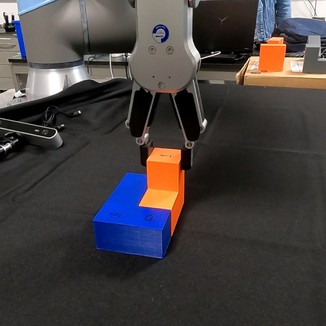}
    \includegraphics[width=0.092\linewidth]{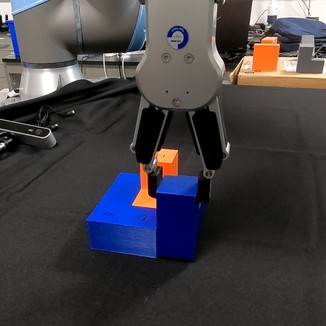}
    \includegraphics[width=0.092\linewidth]{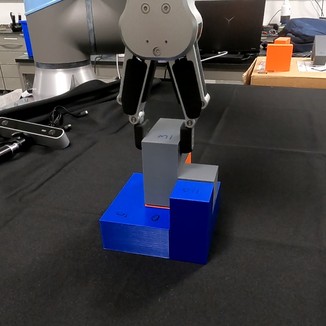}
    \includegraphics[width=0.092\linewidth]{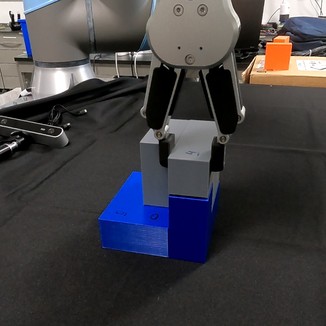}
    \includegraphics[width=0.092\linewidth]{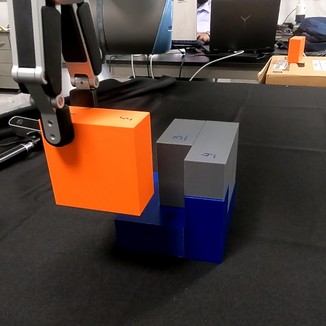}
    \includegraphics[width=0.092\linewidth]{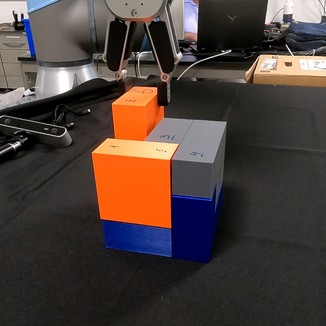}
    \includegraphics[width=0.092\linewidth]{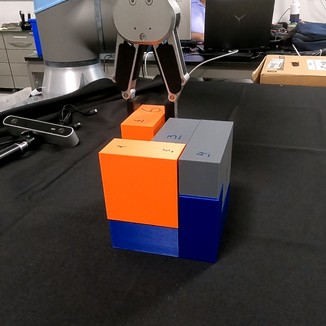}
    \includegraphics[width=0.092\linewidth]{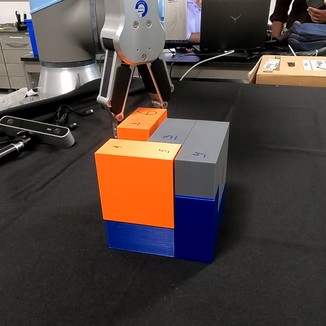}
    \includegraphics[width=0.092\linewidth]{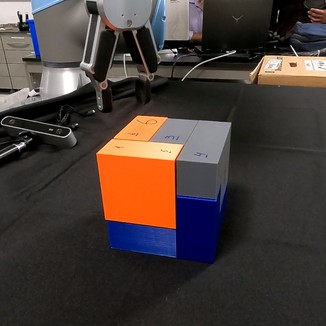}
    \caption{Seven-part soma cube assembly requiring one pushing action. Each image shows the subassembly state after placing the next part; the final part is first placed at the edge of the subassembly and then pushed into its assembly pose. Total assembly time: 12~min.}
    \label{fig:soma2}
    \vspace{1em}
    \centering
    \includegraphics[width=0.092\linewidth]{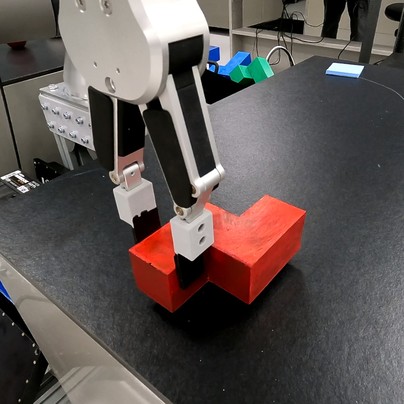}
    \includegraphics[width=0.092\linewidth]{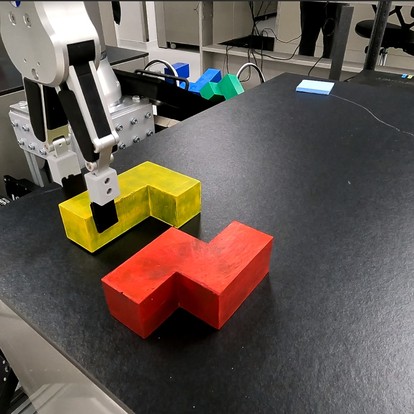}
    \includegraphics[width=0.092\linewidth]{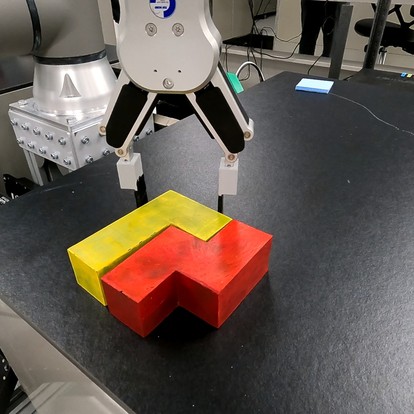}
    \includegraphics[width=0.092\linewidth]{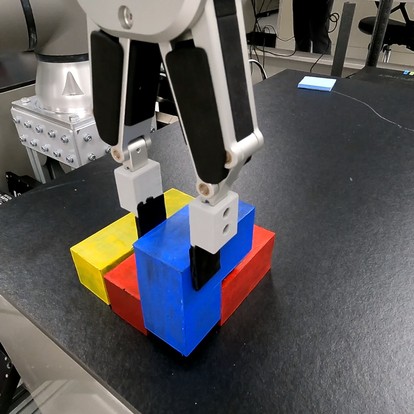}
    \includegraphics[width=0.092\linewidth]{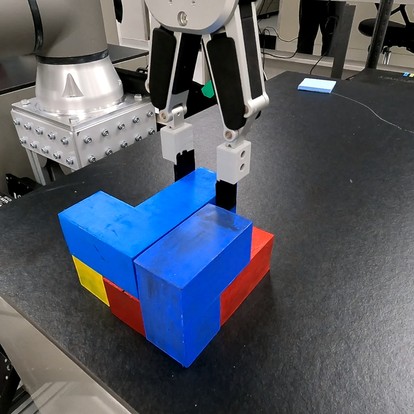}
    \includegraphics[width=0.092\linewidth]{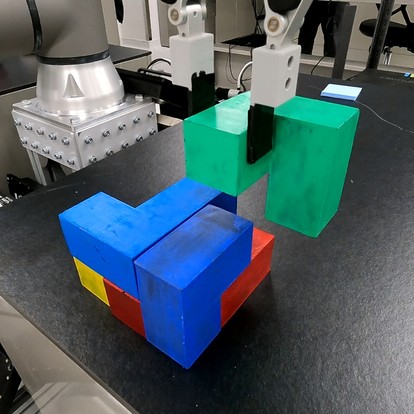}
    \includegraphics[width=0.092\linewidth]{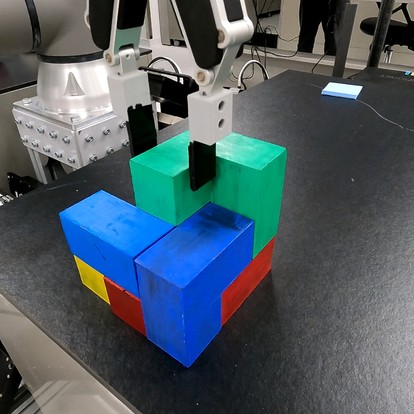}
    \includegraphics[width=0.092\linewidth]{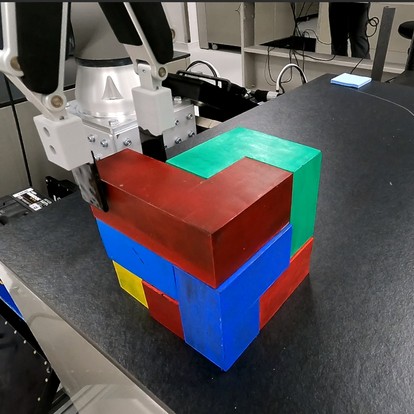}
    \includegraphics[width=0.092\linewidth]{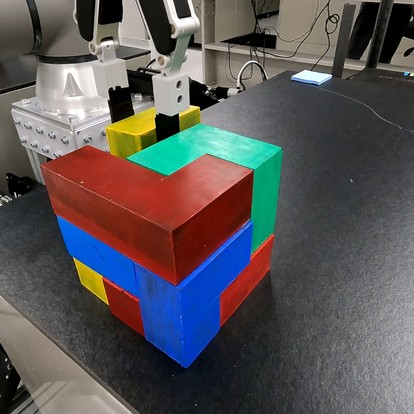}
    \includegraphics[width=0.092\linewidth]{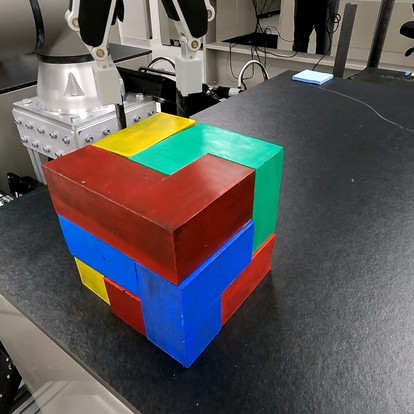}
    \caption{Seven-part soma cube assembly requiring two pushing actions. The second and final parts are each first placed at an intermediate pose and then pushed into their target assembly poses. Total assembly time: 14~min.}
    \label{fig:soma0}
    \vspace{1em}
    \centering
    \subfigure[Part 1]{
        \includegraphics[width=0.155\textwidth]{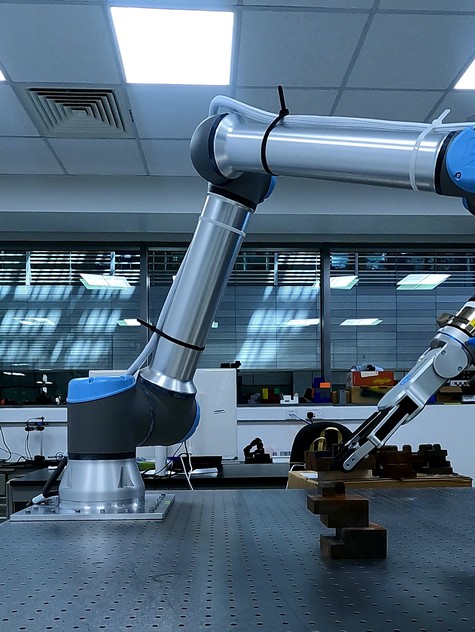}
        \label{fig:tower_step1}
    }\!\!\!
    \subfigure[Part 2]{
        \includegraphics[width=0.155\textwidth]{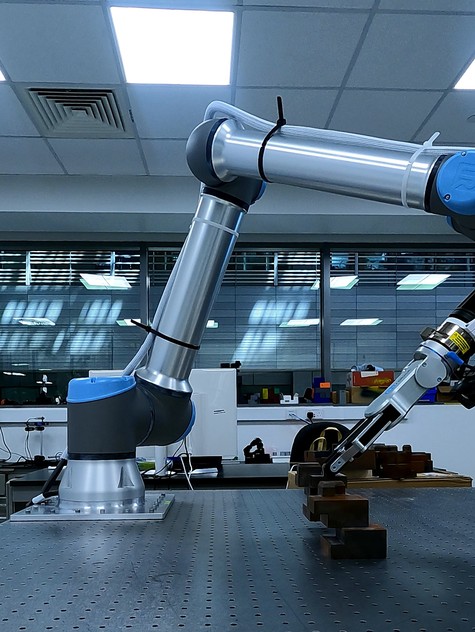}
        \label{fig:tower_step2}
    }\!\!\!
    \subfigure[Part 3]{
        \includegraphics[width=0.155\textwidth]{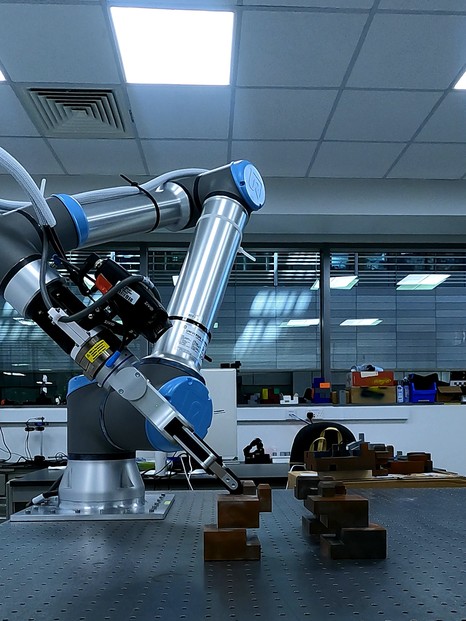}
        \label{fig:tower_step3}
    }\!\!\!
    \subfigure[Part 4]{
        \includegraphics[width=0.155\textwidth]{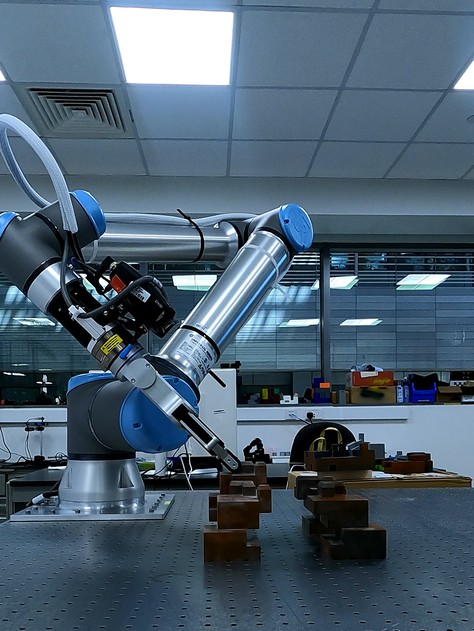}
        \label{fig:tower_step4}
    }\!\!\!
    \subfigure[Part 5]{
        \includegraphics[width=0.155\textwidth]{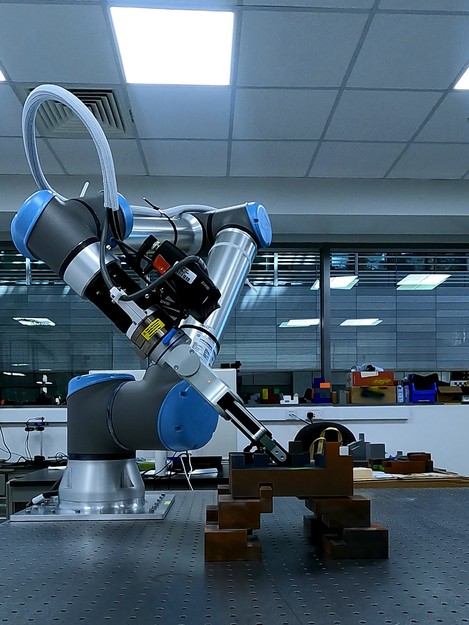}
        \label{fig:tower_step5}
    }\!\!\!
    \subfigure[Part 6]{
        \includegraphics[width=0.155\textwidth]{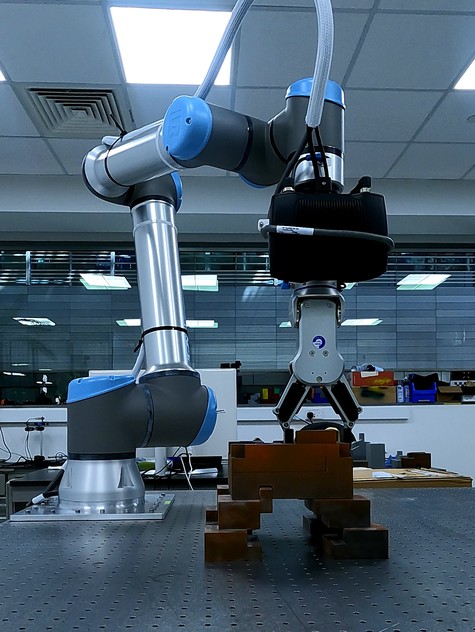}
        \label{fig:tower_step6}
    }\\
    \subfigure[Part 7]{
        \includegraphics[width=0.155\textwidth]{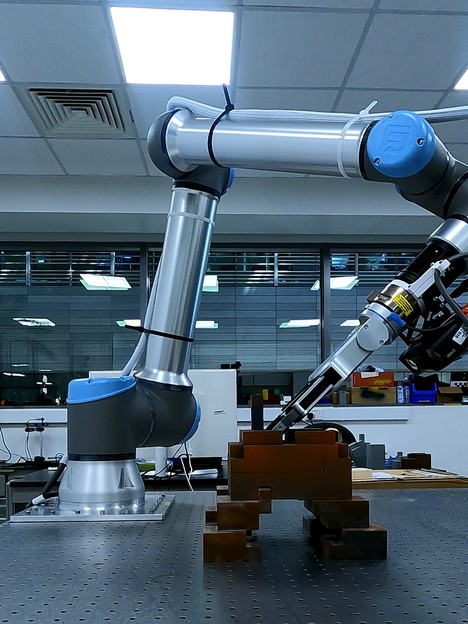}
        \label{fig:tower_step7}
    }\!\!\!
    \subfigure[Part 8]{
        \includegraphics[width=0.155\textwidth]{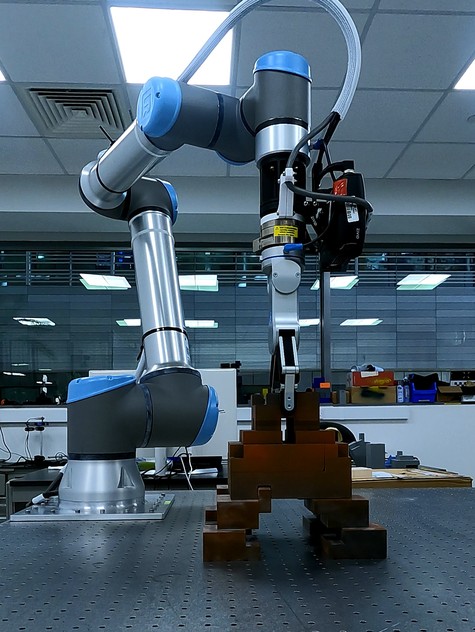}
        \label{fig:tower_step8}
    }\!\!\!
    \subfigure[Part 9]{
        \includegraphics[width=0.155\textwidth]{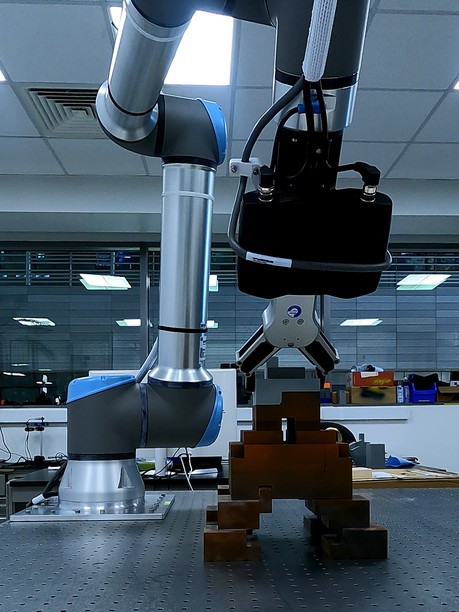}
        \label{fig:tower_step9}
    }\!\!\!
    \subfigure[Part 10]{
        \includegraphics[width=0.155\textwidth]{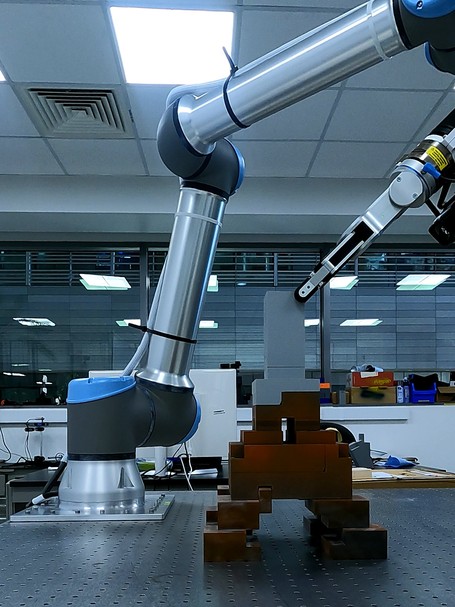}
        \label{fig:tower_step10}
    }\!\!\!
    \subfigure[Part 11]{
        \includegraphics[width=0.155\textwidth]{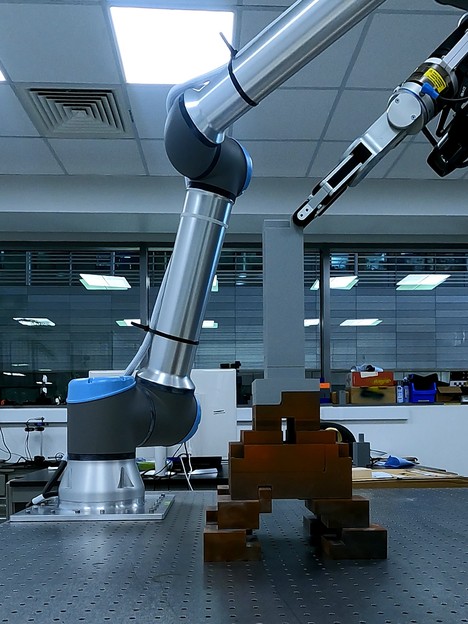}
        \label{fig:tower_step11}
    }\!\!\!
    \subfigure[Part 12]{
        \includegraphics[width=0.155\textwidth]{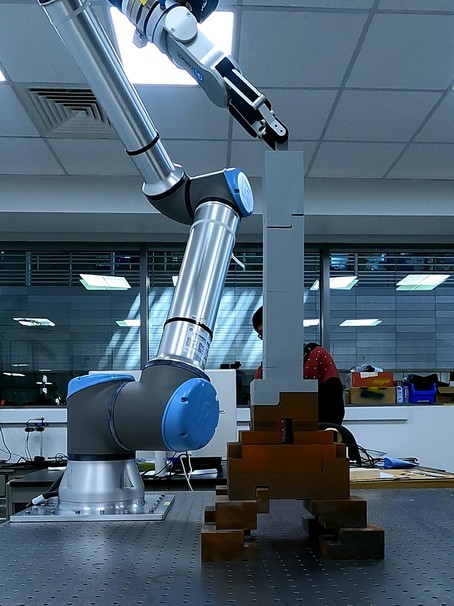}
        \label{fig:tower_step12}
    }
    \caption{Twelve-part voxelized tower assembly sequence. Each image shows the subassembly state after inserting the corresponding part. Insertion of parts 5--12 begins under admittance control. Total assembly time: 17~min.}
    \label{fig:tower0}
\end{figure*}
\begin{figure*}[t]
\centering
    \newlength{\subfigurewidth}
    \setlength{\subfigurewidth}{0.18\textwidth} 
    \subfigure[Part 1]{
        \includegraphics[width=.76\subfigurewidth]{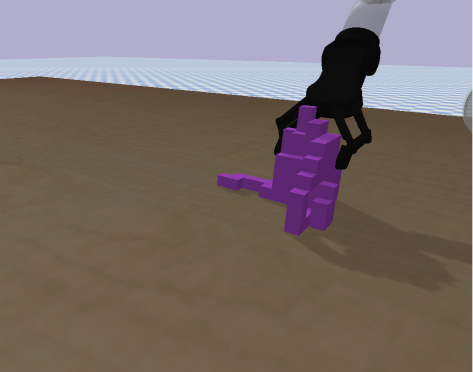}
        \label{fig:house_step1}
    }\!\!\!\!\!
    \subfigure[Part 2]{
        \includegraphics[width=.76\subfigurewidth]{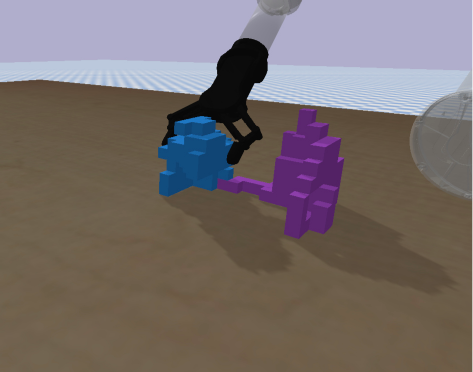}
        \label{fig:house_step2}
    }\!\!\!\!\!
    \subfigure[Part 3]{
        \includegraphics[width=.76\subfigurewidth]{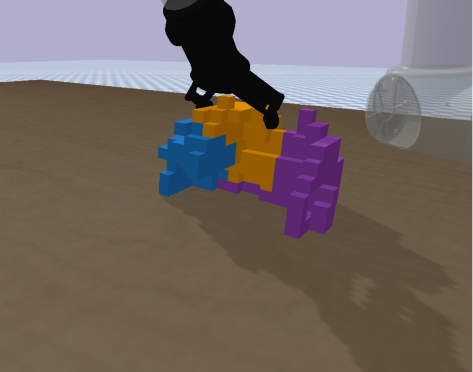}
        \label{fig:house_step3}
    }\!\!\!\!\!
    \subfigure[Part 4]{
        \includegraphics[width=.76\subfigurewidth]{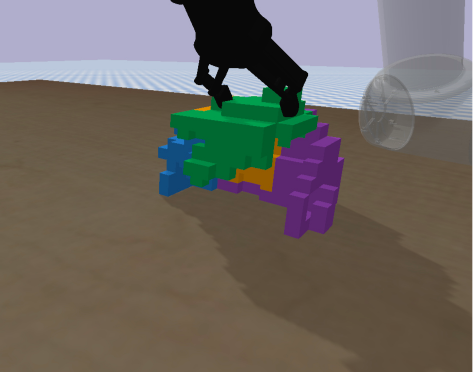}
        \label{fig:house_step4}
    }\!\!\!\!\!
    \subfigure[Part 5]{
        \includegraphics[width=.76\subfigurewidth]{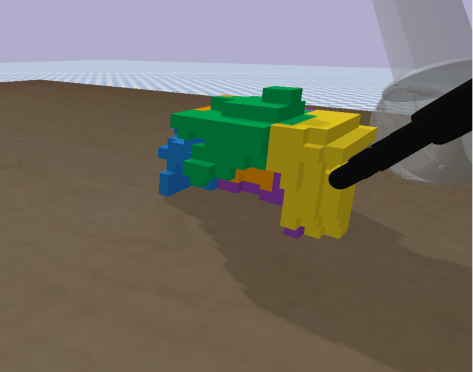}
        \label{fig:house_step5}
    }\!\!\!\!\!
    \subfigure[Part 6]{
        \includegraphics[width=.76\subfigurewidth]{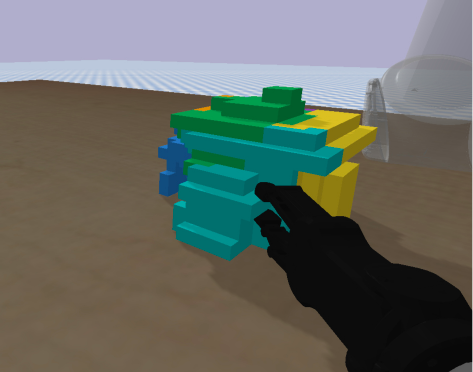}
        \label{fig:house_step6}
    }\!\!\!\!\!
    \subfigure[Part 7]{
        \includegraphics[width=.76\subfigurewidth]{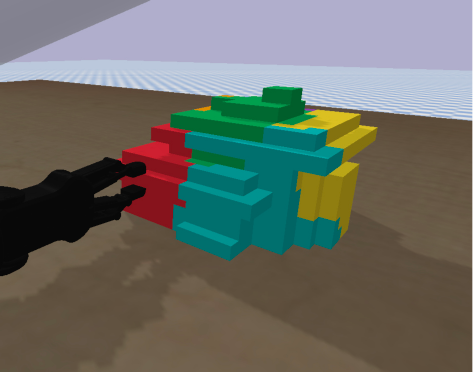}
        \label{fig:house_step7}
    }
    \caption{Seven-part voxelized house assembly sequence in PyBullet.
    }
    \label{fig:house_assembly}
\end{figure*}

\subsubsection{Physical Validation on Soma Cube and Tower Assembly} \label{sec:physical_validation}
Fig.~\ref{fig:soma2} shows the assembly sequence for a seven-part soma cube in which the final part requires pushing: it cannot be placed directly into its assembly pose because the gripper collides with the existing subassembly. Instead, the part is first placed at the edge of the subassembly---with its center of mass supported by a solid surface---and then pushed into its assembly pose.

Fig.~\ref{fig:soma0} shows a second seven-part soma cube variant in which two parts---the second and the last---must each be pushed into their assembly poses. The assemblies in Figs.~\ref{fig:soma2} and~\ref{fig:soma0} completed in 12 and 14~minutes, respectively. Parts not requiring pushing averaged 100~s and those requiring pushing 117~s, dominated by 4-side scanning and pose estimation ($\approx$70~s per part), followed by picking and placing ($\approx$25~s), with pushing adding a further $\approx$25~s.

Fig.~\ref{fig:tower0} shows the assembly sequence for a voxelized 12-part tower. The total assembly time was 17~min, with 3-side scanning and pose estimation averaging 30~s per part and part handling taking 40--50~s. The shorter scanning time relative to the soma cube experiments follows from using one fewer capture pose (3-side vs.\ 4-side), which reduces both acquisition and registration time.

Most placements in the tower require inserting the part into the existing subassembly, where pose estimation error or limited manipulator accuracy could otherwise cause a collision. For these parts (parts 5--12), MPC drives the part along its planned trajectory until the gap between the part and the subassembly closes to 0.5~mm. The admittance controller of Appendix~\ref{sec:ft_admittance} then takes over until insertion is confirmed, after which MPC completes the remainder of the motion. The switching point back to MPC must be late enough to guarantee that insertion has begun, yet early enough to limit the time under force control. This trade-off is most critical for parts 10 and 11: given their grasp pose, length, and insertion trajectory, these parts slip in the gripper and tip over if admittance control is kept active too long. Parts 1--4, the four legs of the tower, are not inserted into other parts and are driven by MPC for their entire motion.

We repeated each physical assembly five times. All trials succeeded except those in which the experimenter placed a part incorrectly in the workspace, causing a pose estimation error before execution began. When the parts were placed as specified, the assemblies completed successfully in every trial.

\subsubsection{Simulation Experiments on House Assembly}
Fig.~\ref{fig:house_assembly} shows the assembly sequence for a voxelized seven-part house structure. Although it has the same part count as the soma cube sets, its parts are an order of magnitude larger---roughly 100 voxels each, against three to four for the soma cube parts---making it the most geometrically complex of our datasets. Unlike the soma cube and tower experiments, the house assemblies were evaluated only in PyBullet simulation, as the individual parts are too large to fabricate via 3D printing without warping.

As reported in Table~\ref{tab:graph_reduction}, this complexity raises the cost of each feasibility evaluation rather than the size of the search space: high-fidelity edge evaluation averages 3.6\,s without gripper-collision constraints and 24.8\,s with them, against 0.01\,s and 9.0\,s on the soma cube sets, and pre-feasibility time ranges from 40\,s to 102\,s against at most 4\,s, even though the house graphs surviving pre-feasibility reduction are no larger. Without GNN prioritization, House~3 and House~8 require 23 and 29 gripper-unaware edge evaluations, respectively, in a single planning run, reflecting repeated path re-selection after failed evaluations, against at most nine for the other instances. The framework nonetheless discovers a complete, collision-free assembly sequence for every house instance.

\subsubsection{Sequence Planning Evaluation}
We evaluate the GNN sequence planner of Section~\ref{sec:gnn_sequence_planning} by varying the number of candidate sequences $N_{\mathrm c}$ it decodes. An instance is successful if at least one candidate is feasible under the criterion given below. The data are split 70/15/15 into training, validation, and test sets at the graph level. For each method, we report the mean and standard deviation (SD) of success rates across three random seeds.

The full framework experiments use seven-part soma cubes and houses but 12--13-part towers. Labeling an assembly requires evaluating every edge of its unconstrained graph $\bar G$, a number that reaches $53{,}248$ for 13 parts. We therefore build sequence planning datasets of seven-part decompositions for all three categories, whose unconstrained graphs contain 128 nodes and 448 edges. Each category contains 700 instances that admit at least one feasible sequence under the gripper-unaware labels of Section~\ref{sec:gnn_sequence_planning}. During data generation, decompositions that differ only in part indices, rotation, or planar translation are treated as duplicates and removed.

Table~\ref{tab:sequence_planning_datasets} summarizes the three categories. Of the $7!=5{,}040$ possible assembly sequences, far fewer are feasible in the house and tower datasets than in the soma cube dataset, and positive labels are correspondingly less frequent. In the tower dataset, parts are unequal in size: one to six parts have 51--52 voxels, like the smallest parts of the 12--13-part tower in the full framework experiments, and the remaining parts share the other voxels nearly equally. We combine the training splits from all three categories to train a single GNN. The held-out tests therefore assess generalization to unseen decompositions of the same target structures, at a fixed graph size.

\begin{table}[t]
\centering
\caption{Statistics of the seven-part sequence planning datasets.}
\label{tab:sequence_planning_datasets}
\footnotesize
\begin{tabular}{lccc}
\toprule
Statistic & Soma Cube & House & Tower \\
\midrule
Assembly volume (voxels) & 27 & 713 & 775 \\
Part size (voxels) & 3--4 & 101--102 & 51--469 \\
Positive edges (\%) & 28.6 & 10.7 & 3.3 \\
Feasible sequences (median) & 439 & 38 & 2 \\
\bottomrule
\end{tabular}
\end{table}

We compare our model against two learning-based baselines with the same training splits and gripper-unaware labels. \textit{ASAP}~\cite{10611595} predicts the next part to remove from the current subassembly, using a GNN over its parts and their contacts, with each part described by a surface point cloud and handcrafted features as in the original work. We train it on up to $16$ distinct feasible sequences per instance. The edge score of $(v',v)$ is the predicted probability of removing its added part from $v$. We generate candidate sequences from these scores with our shortest path search instead of the simulation-based tree search it uses, so that the candidates of all methods depend on their learned scores alone. \textit{S2A}~\cite{chang_robotic_assembly} is trained by reinforcement learning and generates candidate sequences with beam search, as in the original work; only its flattened grid input is replaced with our 3D CNN.
Each method generates $N_{\mathrm c}\in\{1,3,5\}$ candidate sequences. In this evaluation and the ablations of Table~\ref{tab:sequence_planning_ablation}, the heuristic placement weight is disabled ($\beta = 0$), so that candidates are ranked by the learned scores alone. A candidate succeeds if all of its edges are locally feasible, i.e., $F(v',v)=1$. 

\begin{figure}[t]
\centering
\includegraphics[width=\columnwidth, trim=0 5.8bp 0 0]{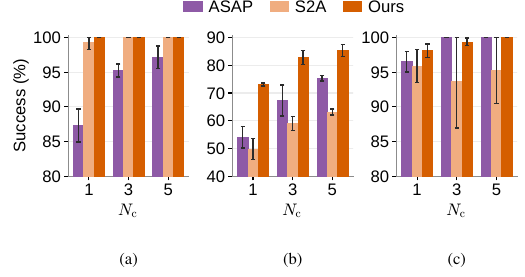}
\caption{Sequence planning success versus the number of candidate sequences $N_{\mathrm c}$ on (a) soma cube, (b) house, and (c) tower. Bars and error bars show mean $\pm$ SD across three seeds; error bars are truncated at $100\%$. S2A uses beam search, and the other two methods use shortest path search.}
\label{fig:sequence_planning}
\end{figure}

Fig.~\ref{fig:sequence_planning} compares the three methods. With a single candidate, our model achieves the highest success in every category. On the soma cube dataset, our model and S2A exceed $99\%$, while ASAP stays below $90\%$. On the tower dataset, all three methods exceed $95\%$. The house dataset is the most challenging, with our model above $70\%$ and both baselines around $50\%$. More candidates benefit all methods, particularly on the house dataset. Our model nearly saturates the soma cube and tower datasets with three candidates and still outperforms both baselines on the house dataset with five. ASAP gains the most from additional candidates, reaching full success on the tower dataset with three and narrowing its gap to our model on the soma cube and house datasets. S2A improves on the house dataset by about as much as our model, so the gap between them remains. On the tower dataset, S2A shows no gain and varies more across seeds than the other methods.

These differences are consistent with how each baseline is supervised. ASAP is trained by imitating sampled feasible assembly sequences. At each subassembly visited along a sampled sequence, only the part that sequence removes next is labeled positive. Every other part is labeled negative, including parts whose removal would lead to a different feasible sequence, so these parts become false negatives. Because the soma cube dataset has by far the most feasible sequences (Table~\ref{tab:sequence_planning_datasets}), false negatives make up $63\%$ of its negative labels, compared with $35\%$ on the house dataset and $23\%$ on the tower dataset. Accordingly, the soma cube dataset is the only category in which ASAP falls behind both other methods, whereas on the tower dataset it nearly matches our model. S2A receives the same feasibility signal as our model, but only as a reward observed along the edges its policy visits. Our labels instead cover every edge of $\bar G$ and mark as positive every feasible edge that keeps the goal reachable. To separate the effect of supervision from that of search, we decode our model with the same beam search as S2A and a single candidate: it still reaches $66\%$ on the house dataset (Table~\ref{tab:sequence_planning_ablation}), against $50\%$ for S2A. Supervision therefore accounts for 16 of the 23 percentage points separating the two methods, and our shortest-path decoding for the remaining 7.

Table~\ref{tab:sequence_planning_ablation} ablates the model components with $N_{\mathrm c}=1$ under shortest path search and under the beam search of S2A, which reduces to greedy decoding for a single candidate. With shortest path search, the full model matches or exceeds all variants in every category. The ranking loss contributes most where positive labels are far less frequent: without it, success drops from $73\%$ to around $57\%$ on the house dataset and from around $98\%$ to $92\%$ on the tower dataset, while the soma cube dataset is nearly unaffected. Removing the GATv2 layers or local feasibility costs under $4$ percentage points on the house dataset, but raises the SD across seeds from under $1$ to around $3$--$4$ points. Removing goal reachability reduces house success to around $62\%$, but its effect depends on the search method.

Shortest path search outperforms beam search. For the full model, it matches or exceeds beam search in every category and raises house success from $66\%$ to $73\%$.
On the house dataset, it also reduces the losses from removing the ranking loss or the GATv2 layers. The difference is most pronounced without goal reachability. Trained without $R$, the model receives no signal distinguishing locally feasible edges that lead to dead ends from those that do not, and greedy decoding, which cannot backtrack, commits to such dead ends, succeeding on only around $1\%$ of house and $60\%$ of tower instances. Searching over complete sequences avoids most of these failures, as discussed in Section~\ref{sec:gnn_sequence_planning}. This is consistent with the role of delayed reward in S2A: under greedy decoding, the edge scores themselves must anticipate goal reachability.

\begin{table}[t]
\centering
\caption{Sequence planning ablation with $N_{\mathrm c}=1$. Success rates (\%) are mean$_{\pm\mathrm{SD}}$ across three seeds. w/o GATv2 scores each edge from the CNN features of its nodes, without message passing; w/o $R$ and w/o $F$ train on the labels $F(v',v)$ and $R(v)$ alone, respectively.}
\label{tab:sequence_planning_ablation}
\scriptsize
\setlength{\tabcolsep}{0pt}
\begin{tabular*}{\columnwidth}{@{\extracolsep{\fill}}lcccccc}
\toprule
\multirow{2}{*}{Variant} & \multicolumn{3}{c}{Shortest path search} & \multicolumn{3}{c}{Beam search} \\
\cmidrule(lr){2-4} \cmidrule(lr){5-7}
& Soma & House & Tower & Soma & House & Tower \\
\midrule
Full model & $100.0_{\pm 0.0}$ & $73.0_{\pm 0.5}$ & $98.1_{\pm 1.0}$ & $99.7_{\pm 0.5}$ & $66.0_{\pm 0.5}$ & $97.8_{\pm 1.1}$ \\
w/o GATv2 & $100.0_{\pm 0.0}$ & $70.2_{\pm 3.1}$ & $98.1_{\pm 1.0}$ & $100.0_{\pm 0.0}$ & $58.7_{\pm 2.0}$ & $98.1_{\pm 1.0}$ \\
w/o $\mathcal{L}_{\mathrm{rank}}$ & $99.4_{\pm 0.5}$ & $56.8_{\pm 1.5}$ & $91.7_{\pm 4.3}$ & $99.7_{\pm 0.5}$ & $40.3_{\pm 5.7}$ & $92.7_{\pm 4.5}$ \\
w/o $R$ & $100.0_{\pm 0.0}$ & $61.6_{\pm 4.4}$ & $97.5_{\pm 1.1}$ & $87.3_{\pm 3.8}$ & $1.3_{\pm 0.5}$ & $60.0_{\pm 6.2}$ \\
w/o $F$ & $100.0_{\pm 0.0}$ & $69.5_{\pm 3.8}$ & $97.1_{\pm 1.0}$ & $99.7_{\pm 0.5}$ & $58.4_{\pm 3.8}$ & $97.1_{\pm 1.0}$ \\
\bottomrule
\end{tabular*}
\end{table}

\begin{table*}[t]
\centering
\caption{Planning performance from a single run per instance, without and with GNN prioritization (RRT on a single compute process). Node and edge counts describe the pre-assembly graph after pre-feasibility reduction. \emph{w/o GNN} is the graph search of Section~\ref{sec:graph_construction}; \emph{w/ GNN} is Algorithm~\ref{alg:assembly_sequence_discovery}. Edge-evaluation times (mean $\pm$ SD, in seconds) are over the edges evaluated in the w/o GNN run.}
\label{tab:graph_reduction}
\footnotesize
\setlength{\tabcolsep}{3.5pt}
\begin{tabular}{l c cc cc cc cc cc}
\toprule
\multirow{2}{*}{Assembly Set} & \multirow{2}{*}{Parts} &
\multicolumn{2}{c}{\shortstack{Pre-Assembly\\Graph}} &
\multicolumn{2}{c}{\shortstack{Pre-Feasibility\\Time (s)}} &
\multicolumn{2}{c}{\shortstack{Edge Eval. Trials\\w/o Gripper}} &
\multicolumn{2}{c}{\shortstack{Edge Eval. Trials\\w/ Gripper}} &
\multicolumn{2}{c}{\shortstack{Avg.\ Edge Eval.\\Time (s)}} \\
\cmidrule(lr){3-4} \cmidrule(lr){5-6} \cmidrule(lr){7-8} \cmidrule(lr){9-10} \cmidrule(lr){11-12}
 & & Nodes & Edges & w/o GNN & w/ GNN & w/o GNN & w/ GNN & w/o GNN & w/ GNN & w/o Gripper & w/ Gripper \\
\midrule
Soma Cube 1 & 7 & 64 & 176 & 3.12 & 0.18 & 7 & 7 & 7 & 7 & $0.01 \pm 0.00$ & $9.16 \pm 8.34$ \\
Soma Cube 2 & 7 & 42 & 95 & 2.35 & 0.20 & 7 & 7 & 7 & 7 & $0.01 \pm 0.00$ & $11.99 \pm 13.55$ \\
Soma Cube 3 & 7 & 52 & 128 & 2.52 & 0.22 & 7 & 7 & 7 & 7 & $0.01 \pm 0.00$ & $5.46 \pm 6.70$ \\
Soma Cube 4 & 7 & 46 & 107 & 2.33 & 0.20 & 7 & 7 & 7 & 7 & $0.01 \pm 0.00$ & $4.75 \pm 6.80$ \\
Soma Cube 5 & 7 & 35 & 70 & 2.02 & 0.23 & 7 & 7 & 7 & 7 & $0.01 \pm 0.00$ & $5.50 \pm 5.94$ \\
Soma Cube 6 & 7 & 46 & 111 & 2.28 & 0.21 & 9 & 7 & 9 & 7 & $0.02 \pm 0.02$ & $22.44 \pm 50.55$ \\
Soma Cube 7 & 7 & 36 & 75 & 1.71 & 0.17 & 7 & 7 & 7 & 7 & $0.01 \pm 0.00$ & $4.56 \pm 4.67$ \\
Soma Cube 8 & 7 & 66 & 176 & 3.10 & 0.23 & 7 & 7 & 7 & 7 & $0.01 \pm 0.00$ & $7.92 \pm 5.78$ \\
House 1 & 7 & 46 & 102 & 52.51 & 5.71 & 7 & 7 & 7 & 7 & $0.54 \pm 0.56$ & $30.90 \pm 30.01$ \\
House 2 & 7 & 38 & 75 & 46.43 & 5.08 & 7 & 7 & 7 & 7 & $0.49 \pm 0.76$ & $20.59 \pm 25.61$ \\
House 3 & 7 & 30 & 55 & 59.75 & 7.93 & 23 & 7 & 7 & 7 & $10.52 \pm 17.35$ & $19.15 \pm 22.94$ \\
House 4 & 7 & 17 & 26 & 87.05 & 13.94 & 7 & 8 & 7 & 7 & $0.88 \pm 0.78$ & $16.03 \pm 18.65$ \\
House 5 & 7 & 10 & 11 & 102.18 & 16.50 & 9 & 7 & 7 & 7 & $3.64 \pm 7.89$ & $21.15 \pm 24.67$ \\
House 6 & 7 & 38 & 75 & 48.90 & 5.83 & 7 & 7 & 7 & 7 & $0.72 \pm 0.88$ & $26.92 \pm 28.65$ \\
House 7 & 7 & 27 & 49 & 64.36 & 8.65 & 7 & 7 & 7 & 7 & $0.95 \pm 0.93$ & $28.45 \pm 27.29$ \\
House 8 & 7 & 47 & 106 & 40.20 & 4.33 & 29 & 7 & 7 & 7 & $10.85 \pm 14.74$ & $35.38 \pm 28.09$ \\
Tower 1 & 12 & 24 & 40 & 405.75 & 58.57 & 12 & 12 & 12 & 12 & $0.30 \pm 0.35$ & $3.94 \pm 3.61$ \\
Tower 2 & 12 & 27 & 47 & 384.67 & 45.82 & 12 & 12 & 12 & 12 & $0.28 \pm 0.33$ & $5.87 \pm 8.57$ \\
Tower 3 & 13 & 28 & 48 & 506.23 & 56.83 & 13 & 13 & 13 & 13 & $0.32 \pm 0.37$ & $4.19 \pm 4.54$ \\
Tower 4 & 13 & 22 & 30 & 1136.43 & 112.08 & 13 & 13 & 13 & 13 & $0.36 \pm 0.36$ & $5.78 \pm 4.84$ \\
Tower 5 & 12 & 25 & 42 & 383.80 & 47.26 & 12 & 12 & 12 & 12 & $0.35 \pm 0.41$ & $4.23 \pm 3.77$ \\
Tower 6 & 12 & 27 & 47 & 195.87 & 18.93 & 12 & 12 & 12 & 12 & $0.24 \pm 0.42$ & $4.26 \pm 3.36$ \\
Tower 7 & 13 & 26 & 43 & 456.12 & 23.22 & 13 & 13 & 13 & 13 & $0.32 \pm 0.49$ & $6.77 \pm 8.19$ \\
Tower 8 & 12 & 24 & 40 & 394.60 & 58.13 & 12 & 12 & 12 & 12 & $0.31 \pm 0.34$ & $3.16 \pm 2.76$ \\
\bottomrule
\end{tabular}
\end{table*}

\subsubsection{Graph Reduction and Search Efficiency}
Table~\ref{tab:graph_reduction} summarizes the performance of the assembly graph discovery framework across the 24 assembly sets, reporting the size of the pre-assembly graph after pre-feasibility reduction, the time to generate it, and the number and average duration of high-fidelity edge evaluations---both with and without gripper-collision constraints---for the search with and without GNN prioritization.

Both the LP formulation in \eqref{eq:stability_lp}, used for the subassembly stability check, and the QP formulation in \eqref{eq:qp_planning}, used for the dislocation test, are solved using the Gurobi optimization solver \cite{gurobi}. Each pre-feasibility test is computationally inexpensive relative to high-fidelity edge evaluation, since the latter requires solving a long sequence of QP formulations---one per step of the simulated trajectory---to compute a full disassembly path for the target part. Because the tests are applied to every candidate subset and edge, however, their total cost grows with the lattice, and for the towers it dominates the search without GNN prioritization: on Tower~4, generating the pre-assembly graph takes 1,136\,s, whereas each of its 13 gripper-aware edge evaluations takes 5.78\,s on average.

To contextualize the scale of this reduction, consider the unconstrained case in which every subset of parts forms a structurally stable subassembly and every single-part addition is a feasible assembly action. In this case, the candidate graph $\bar G=(\bar{\mathbb V},\bar{\mathbb E})$ coincides with the Boolean lattice on $M$ elements: each of the $2^M$ subsets contributes one node, and each subset admits exactly $M$ possible single-part additions or removals, giving $|\bar{\mathbb{V}}| = 2^M$ nodes and $|\bar{\mathbb{E}}| = M \cdot 2^{M-1}$ edges. For $M = 13$, the largest part count in our tower sets, this yields $2^{13} = 8{,}192$ nodes and $13 \cdot 2^{12} = 53{,}248$ edges.

In practice, structural-stability and dislocation filtering (Section~\ref{sec:graph_pre_generation}) reduce this substantially. Across the eight tower instances, the largest graph surviving pre-feasibility reduction has only 28 nodes and 48 edges (Tower~3), and every tower graph retains less than $0.7\%$ of the nodes and $0.2\%$ of the edges of its unconstrained lattice---a reduction of more than $99.3\%$ and $99.8\%$, respectively. The reduction is smaller for the seven-part soma cube and house instances, whose 128-node, 448-edge lattices leave less to prune: their surviving graphs retain at most 66 nodes and 176 edges. This confirms that the pre-feasibility hierarchy curbs the graph's combinatorial growth, increasingly so as the number of parts grows, before the more expensive high-fidelity evaluation stage is invoked.

The full framework experiments use the GNN trained on the sequence planning datasets. For the 12- and 13-part tower assembly sets, it therefore scores unconstrained graphs of up to $8{,}192$ nodes, although it was trained only on seven-part graphs with 128 nodes. GNN prioritization reduces both principal costs of the search: pre-feasibility checking and failed high-fidelity evaluations. Since individual edge evaluations are stochastic, we compare pre-feasibility time and the number of edge evaluations rather than total planning time. Pre-feasibility time is the time spent on the stability and dislocation tests of Section~\ref{sec:graph_pre_generation}. Without the GNN, these tests are applied to every node and edge of the lattice; with the GNN, only to those along its candidate sequences, taken in order of increasing path cost until a feasible one is found among at most $N_{\mathrm c} = 5$. Pre-feasibility time falls by $92\%$ on the soma cube sets, $86\%$ on the house sets, and $89\%$ on the tower sets. These figures exclude GNN inference, which takes about 3~ms on the seven-part instances and 0.21~s on the 13-part towers;\footnote{Graph construction, the forward pass, and the shortest path search take 1.4--1.6, 1.0--1.1, and 0.4~ms for a seven-part graph and 53, 39, and 120~ms for a 13-part graph. Times are medians over 100 runs and exclude one-time model loading.} including it would lower each reduction by less than 0.2 percentage points.

The GNN also eliminates most failed evaluations. On House~3 and House~8, gripper-unaware evaluations drop from 23 and 29 to 7, the minimum for a seven-part assembly, and on Soma~Cube~6 from 9 to 7. Every tower instance requires exactly one evaluation per part. The one regression is House~4, where gripper-unaware evaluations rise from 7 to 8.

\subsection{Discussion}
Across our assembly datasets, edges verified as feasible without considering gripper geometry typically remain feasible once gripper geometry is included, provided grasp-to-push recovery is permitted: passing the part-only dislocation and disassembly checks performed without a gripper model (Sections~\ref{sec:graph_pre_generation} and~\ref{sec:algorithm_implementation}) is, in practice, a useful proxy for gripper-aware feasibility.

This near-equivalence is itself a consequence of adopting multiple manipulation skills. Under a grasp-only strategy, gripper geometry disconnects many edges in the soma cube sets that were verified as feasible without it, since parts disassemblable in isolation---i.e., without considering the gripper---often cannot be grasped and removed once the gripper's physical extent is taken into account. In our experiments, every soma cube assembly required pushing: each sequence found for the eight soma cube instances includes at least one grasp-to-push transition. The addition of the non-prehensile pushing skill and its grasp-to-push action mechanism (Section~\ref{sec:graph_refinement}) closes most of this gap.

The one exception we observed occurs in Soma~Cube~6 in the search without GNN prioritization. Its final part passes the gripper-unaware check but can neither be grasped and disassembled directly nor placed by the grasp-to-push action: its only feasible motion is a vertical drop into place from above, which neither modeled skill can perform and which, with our gripper, risks impacts that could misalign the subassembly. The edge is therefore discarded, and the search finds an alternative sequence at the cost of two additional edge evaluations (Table~\ref{tab:graph_reduction}).

Closing the remaining gap therefore requires additional manipulation skills, such as suction-based grasping that would allow this drop-in motion to be executed without risking collision.

\section{Conclusion and Limitations} \label{sec:conclusion}
We presented a framework for robotic assembly sequence planning that integrates multi-level feasibility evaluation, learned search guidance, and force-guided execution on a physical robot. Inexpensive stability and dislocation tests remove more than $99\%$ of the unconstrained graph on the 12- and 13-part towers, and a non-prehensile pushing skill restores the connectivity that gripper geometry would otherwise break. A learned sequence planner accelerates the search without replacing its verification: a GNN trained on gripper-unaware labels achieves the highest single-candidate success among the compared methods and, within the full framework, reduces pre-feasibility time by $89\%$ while transferring from seven-part training graphs to 12- and 13-part towers. Physical experiments on a UR10e demonstrate assembly of structures with up to 12 parts.

The main limitation is the restriction to unit-cube parts. Graph construction and feasibility evaluation operate on contacts and do not depend on it, but extending the framework to general geometries requires a general-purpose grasp planner and, for the GNN, a shape encoder beyond voxel occupancy. Future work includes additional manipulation skills such as suction-based drop-in placement, dual-arm assembly, and planning under pose uncertainty.

\appendix
\begin{figure}
    \centering
    \includegraphics[width=1.0\linewidth]{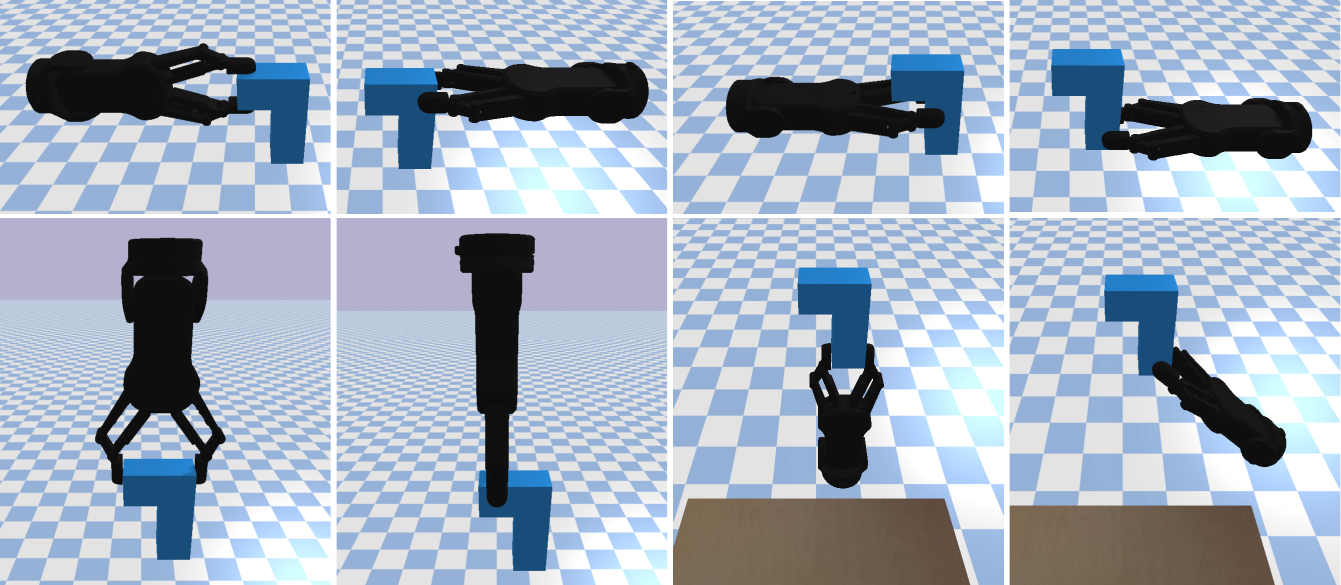}
    \caption{An illustration of identifying feasible grasping poses. Eight samples of such poses are illustrated.}
    \label{fig:feasible_grasping}
\end{figure}

\begin{figure}
    \centering
    \subfigure[]{
        \includegraphics[width=.3\linewidth]{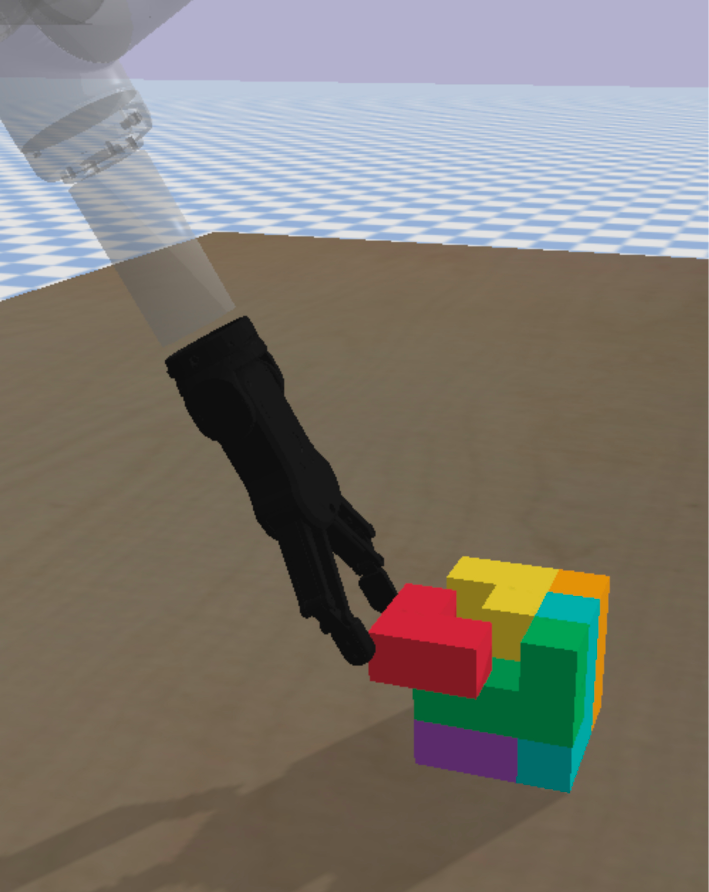}
        
    }
    \subfigure[]{
    \includegraphics[width=.6\linewidth]{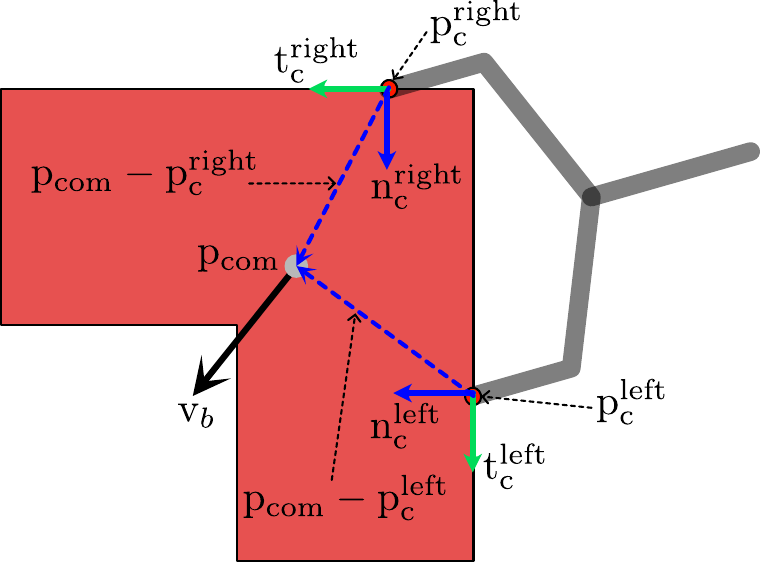}
    }
    \caption{An illustration of the process for selecting two contact points for object pushing.}
    \label{fig:push_contact_selection}
\end{figure}

\subsection{Grasping for Part Assembly}
\label{sec:grasping}

\subsubsection{Grasp Pose Determination}
A grasp pose is defined by the midpoint between the gripper's two fingertips and their orientation at contact. Since all part geometries are known \textit{a priori}, we precompute a set of feasible grasp poses $\mathbb{G}_i$ for each part $i \in \{1, \dots, M\}$ offline. Exploiting the unit-cube structure of each part, we identify candidate poses that enable the gripper to grasp one or more aligned unit cubes whose combined width does not exceed the gripper's maximum opening. Grasp orientations are restricted to integer multiples of $45^\circ$, and candidates that cause collision between the gripper and the part are discarded. Fig.~\ref{fig:feasible_grasping} illustrates this construction.

\subsubsection{Assembly Path Determination}
To assess disassemblability, we simulate the gripper holding the part at a candidate grasp pose, with the remaining parts of the subassembly held fixed. At each of up to $10{,}000$ iterations, we solve the QP in \eqref{eq:qp_planning} and advance the pose of the gripper--part system by the resulting $\Delta X$ over a step size of $\Delta t = 0.0001$~s. Each element of $\Delta X_{\text{init}}$ is drawn uniformly at random from $[-1, 1]$ and is redrawn whenever \eqref{eq:qp_planning} returns only the trivial solution $\Delta X = 0$, indicating that the current perturbation admits no feasible progress. The contact points required to formulate the constraints in \eqref{eq:qp_planning} are identified using the contact detection functionality provided by PyBullet. The part is declared disassemblable once a positive clearance margin ($1$~mm in our simulations) is achieved between it and the remaining subassembly.

Once the part is separated, RRT is applied to extend the disassembly path to a pre-defined location in open, obstacle-free space, subject to a maximum planning time budget of 50~s, after which the edge is declared infeasible.\footnote{Since RRT is applied only after the part has been freed, this step completes substantially faster than the initial disassembly search.} The assembly path is then obtained by reversing the disassembly path.

\subsection{Pushing for Part Assembly}
\label{sec:pushing}
The pushing action is restricted to a plane parallel to the supporting surface. We identify the horizontal plane through the part's center of mass $\mathrm{p}_\text{com}$ and search for two contact points, $\mathrm{p}_\mathrm{c}^\text{left}$ and $\mathrm{p}_\mathrm{c}^\text{right}$ (Fig.~\ref{fig:push_contact_selection}), satisfying the three criteria below. Throughout, $\epsilon > 0$ is a numerical tolerance that keeps each criterion strictly satisfied rather than marginally so; we set $\epsilon = 0.1$ in our implementation.

\textbf{(i) Geometric feasibility.} The distance between $\mathrm{p}_\mathrm{c}^\text{left}$ and $\mathrm{p}_\mathrm{c}^\text{right}$ must not exceed the gripper's maximum opening, and the gripper must be able to place its fingertips at both points without colliding with the part.

\textbf{(ii) Directional consistency and slip reduction.} Let $\mathrm{n}_\mathrm{c}^\text{left}$ and $\mathrm{n}_\mathrm{c}^\text{right}$ denote the inward contact normals at each point. To ensure both contacts support the desired pushing direction $\mathrm{v}_b$, we require
\begin{equation}
    \mathrm{n}_\mathrm{c}^\text{left} \cdot \mathrm{v}_b > \epsilon,
    \qquad
    \mathrm{n}_\mathrm{c}^\text{right} \cdot \mathrm{v}_b > \epsilon.
\end{equation}
To reduce slip, the tangential components of $\mathrm{v}_b$ at each contact,
\begin{equation}
    \mathrm{t}_\mathrm{c}^\text{left} = \mathrm{v}_b - 
    (\mathrm{v}_b \cdot \mathrm{n}_\mathrm{c}^\text{left})
    \mathrm{n}_\mathrm{c}^\text{left}, \quad
    \mathrm{t}_\mathrm{c}^\text{right} = \mathrm{v}_b - 
    (\mathrm{v}_b \cdot \mathrm{n}_\mathrm{c}^\text{right})
    \mathrm{n}_\mathrm{c}^\text{right},
\end{equation}
must satisfy
\begin{equation}
    \frac{\mathrm{t}_\mathrm{c}^\text{left}}
    {\|\mathrm{t}_\mathrm{c}^\text{left}\|_2}
    \cdot
    \frac{\mathrm{t}_\mathrm{c}^\text{right}}
    {\|\mathrm{t}_\mathrm{c}^\text{right}\|_2} < 1 - \epsilon,
\end{equation}
so that the two tangential directions are not aligned, which would otherwise promote slip along a common direction.

\textbf{(iii) Rotation cancellation.} Contact forces during pushing may induce rotational moments on the part. To suppress net rotation, the moments generated at the two contact points must act in opposite senses, which we enforce as
\begin{equation}
    (\mathrm{p}_\mathrm{c}^\text{left} - \mathrm{p}_\text{com}) 
    \times \mathrm{v}_b < -\epsilon, \quad (\mathrm{p}_\mathrm{c}^\text{right} - \mathrm{p}_\text{com}) 
    \times \mathrm{v}_b > \epsilon.
\end{equation}
Once a valid contact pair is identified, the gripper moves along $\mathrm{v}_b$ to push the part to its target location.

\subsection{Model Predictive Control}
\label{sec:mpc}
Let $\mathbf{p}_{ee} = (x_{ee}, y_{ee}, z_{ee})$ denote the position of the end-effector in the manipulator base frame, and let $\mathbf{q} = (q_x, q_y, q_z, q_w)$ denote its orientation, represented as a unit quaternion. Let $\boldsymbol{\theta} = (\theta_1, \dots, \theta_6)$ denote the joint angles. Correspondingly, let $\dot{\mathbf{p}}_{ee} = (v_x, v_y, v_z)$ and $\boldsymbol{\omega}_{ee} = (\omega_x, \omega_y, \omega_z)$ denote the linear and angular velocity of the end-effector, and let $\dot{\boldsymbol{\theta}} = (\dot{\theta}_1, \dots, \dot{\theta}_6)$ denote the joint velocities, all expressed in the manipulator base frame.

We formulate the MPC as the following optimal control problem (OCP):
\begin{align}
\label{eq:MPC_OCP}
    \min_{\mathbf{X}(\cdot),\, \mathbf{u}(\cdot)} \quad & \int_0^T L(\mathbf{X}(\tau), \mathbf{u}(\tau)) \, d\tau \\
    \textrm{subject to} \quad
        & \mathbf{X}(0) = \mathbf{X}_0 \notag \\
        & \dot{\mathbf{X}}(t) = f(\mathbf{X}(t), \mathbf{u}(t)), \quad t \in [0, T) \notag \\
        & h_{\text{min}} \leq h(\mathbf{X}(t), \mathbf{u}(t)) \leq h_{\text{max}}, \quad t \in (0, T) \notag \\
        & \mathbf{X}_{\text{min}} \leq \mathbf{X}(t) \leq \mathbf{X}_{\text{max}}, \quad t \in (0, T) \notag \\
        & \mathbf{u}_{\text{min}} \leq \mathbf{u}(t) \leq \mathbf{u}_{\text{max}}, \quad t \in [0, T) \notag
\end{align}
where $\mathbf{X}_0$ is the measured initial state. The state and control input are
\begin{align*}
    \mathbf{X} &= \bigl(\theta_1,\, \dots,\, \theta_6,\,
              x_{ee},\, y_{ee},\, z_{ee},\, q_x,\, q_y,\, q_z,\, q_w
             \bigr)^T \in \mathbb{R}^{13}, \\
    \mathbf{u} &= \dot{\boldsymbol{\theta}} \in \mathbb{R}^6,
\end{align*}
so that the control input is the vector of commanded joint velocities. The dynamics $f$ are derived from the manipulator's forward kinematics and Jacobian, mapping joint positions and commanded joint velocities to the rate of change of the full state.

The stage cost is quadratic in the tracking error,
\begin{equation}
    L(\mathbf{X}(\tau), \mathbf{u}(\tau)) = \frac{1}{2}(\mathbf{y} - \mathbf{y}_{\mathrm{ref}})^T
    \mathbf{W} (\mathbf{y} - \mathbf{y}_{\mathrm{ref}}),
\end{equation}
where $\mathbf{W} \succeq 0$ is a diagonal weight matrix, $\mathbf{y}_{\mathrm{ref}}$ is the reference output trajectory, and the output vector is
\begin{multline*}
    \mathbf{y} = \bigl(x_{ee},\, y_{ee},\, z_{ee},\, \Delta q_x,\, \Delta q_y,\, \Delta q_z,\,
                  v_x,\, v_y,\, v_z,\, \\
                  \omega_x,\, \omega_y,\, \omega_z,\,
                  \dot{\theta}_1,\, \dots,\, \dot{\theta}_6
                 \bigr)^T \in \mathbb{R}^{18}.
\end{multline*}
Here $\Delta q_x$, $\Delta q_y$, $\Delta q_z$ are the vector part of the quaternion error $\Delta \mathbf{q} = \mathbf{q}_{\mathrm{ref}}^{-1} \otimes \mathbf{q}$ between the reference orientation $\mathbf{q}_{\mathrm{ref}}$ and the current orientation $\mathbf{q}$:
\begin{align*}
    \Delta q_x &= q_{\mathrm{ref}, w}\, q_x - q_w\, q_{\mathrm{ref}, x}
                 + q_{\mathrm{ref}, z}\, q_y - q_{\mathrm{ref}, y}\, q_z, \\
    \Delta q_y &= q_{\mathrm{ref}, w}\, q_y - q_w\, q_{\mathrm{ref}, y}
                 - q_{\mathrm{ref}, z}\, q_x + q_{\mathrm{ref}, x}\, q_z, \\
    \Delta q_z &= q_{\mathrm{ref}, w}\, q_z - q_w\, q_{\mathrm{ref}, z}
                 + q_{\mathrm{ref}, y}\, q_x - q_{\mathrm{ref}, x}\, q_y.
\end{align*}
The vector part alone suffices, since $\Delta \mathbf{q}$ is a unit quaternion and $\Delta q_x = \Delta q_y = \Delta q_z = 0$ if and only if the current and reference orientations coincide (up to sign).

The nonlinear constraint $h(\mathbf{X}(t), \mathbf{u}(t))$ collects six scalar inequalities, which enforce, in order, (i) an elbow-up configuration, by keeping the elbow above the base link; (ii) a minimum horizontal distance of the end-effector from the base axis, which avoids the shoulder singularity; (iii) clearance of the end-effector above the table; (iv, v) clearance between the Zivid camera and the manipulator's forearm; and (vi) clearance of the fingertips above the table:
\begin{equation*}
    \underbrace{\begin{pmatrix}
        0.1807 \\ 0.3^2 \\ 0.094^2 \\ 0.094^2 \\ -0.050
    \end{pmatrix}}_{h_{\text{min}}}
    \leq
    \underbrace{\begin{pmatrix}
        0.1807 - 0.6127\sin\theta_2 \\
        x_{ee}^2 + y_{ee}^2 \\
        \|\mathbf{p}_{\mathrm{zivid}}^{\mathrm{left}} - \mathbf{p}_{\mathrm{ur}}\|^2 \\
        \|\mathbf{p}_{\mathrm{zivid}}^{\mathrm{right}} - \mathbf{p}_{\mathrm{ur}}\|^2 \\
        z_{\mathrm{tip}}
    \end{pmatrix}}_{h(\mathbf{X}(t), \mathbf{u}(t))}
    \leq
    \underbrace{\begin{pmatrix}
        1.2 \\ 1.2^2 \\ 0.99 \\ 0.99 \\ 1.5
    \end{pmatrix}}_{h_{\text{max}}},
\end{equation*}
with all bounds in meters, or square meters in the second, fourth, and fifth rows. Here $\mathbf{p}_{\mathrm{zivid}}^{\mathrm{left}}$ and $\mathbf{p}_{\mathrm{zivid}}^{\mathrm{right}}$ are two points on the camera's connectors, at $(\mp 0.050, -0.090, 0.035)$~m in the flange frame; $\mathbf{p}_{\mathrm{ur}}$ is the origin of the third Denavit--Hartenberg frame, at the end of the forearm; and $z_{\mathrm{tip}}$ is the height of the closed fingertips, $0.4153$~m from the flange. The upper bounds only exclude configurations far outside the task workspace. All six constraints are soft, with violations penalized by slack costs, so that the problem remains feasible when the measured state starts slightly outside a bound.

The state and input bounds are
\begin{align*}
    \mathbf{X}_{\text{min}} &= \bigl(-3.12\,\mathbf{1}_6^T,\, -1.6,\, -1.6,\, 0.03,\, -1.01\,\mathbf{1}_4^T\bigr)^T, \\
    \mathbf{X}_{\text{max}} &= \bigl(3.12\,\mathbf{1}_6^T,\, 1.6,\, 1.6,\, 1.3,\, 1.01\,\mathbf{1}_4^T\bigr)^T, \\
    \mathbf{u}_{\text{min}} &= -\dot{\theta}_{\text{max}}\,\mathbf{1}_6, \qquad
    \mathbf{u}_{\text{max}} = \dot{\theta}_{\text{max}}\,\mathbf{1}_6,
\end{align*}
where $\mathbf{1}_n$ is the vector of $n$ ones, joint angles are in radians, and positions are in meters. Each joint is thus limited to $\pm 3.12$~rad, and the end-effector to $|x_{ee}|, |y_{ee}| \leq 1.6$~m and $0.03 \leq z_{ee} \leq 1.3$~m; the bounds on the quaternion components admit any orientation. The joint velocity limit $\dot{\theta}_{\text{max}}$ depends on the motion type and ranges from $0.05$~rad/s, used during pushing for slow and smooth motion, to $0.6$~rad/s, used for the wide swings of the scanning sequence.

The continuous-time OCP~\eqref{eq:MPC_OCP} is discretized and solved at $50$~Hz with a prediction horizon of $N = 80$ steps. The same controller is used both to track a single reference pose and to follow a reference trajectory during scanning and pick-and-place motions, achieving linear and angular tracking tolerances of $0.1$~mm and $0.12^\circ$, respectively, in both modes.

\subsection{Force Servoing and Admittance Control}
\label{sec:ft_admittance}
Whenever a part must be inserted into the existing subassembly, trajectory following is stopped once the gap between the part and the subassembly closes to 0.5~mm. A dedicated admittance controller, separate from the pose-tracking MPC of Appendix~\ref{sec:mpc}, then regulates the contact force until insertion is confirmed, after which MPC completes the remaining motion (Section~\ref{sec:physical_validation}). The controller follows the standard continuous second-order mass--damper--spring formulation~\cite{zou_approach_2019, deng2021_peginhole, gholampour2025_admittance}:
\begin{equation}
    \mathbf{M} \mathbf{\ddot{p}} + \mathbf{D} \mathbf{\dot{p}}  + \mathbf{K} (\mathbf{p} - \mathbf{p}_{\mathrm d}) = \mathbf{F} - \mathbf{F}_{\mathrm d} = \mathbf{e}_{\mathrm f},
\end{equation}
where $\mathbf{p}=(x,y,z)$ and $\mathbf{p}_{\mathrm d}=(x_{\mathrm d}, y_{\mathrm d}, z_{\mathrm d})$ are the current and desired end-effector positions, $\mathbf{F}=(F_x,F_y,F_z)$ and $\mathbf{F}_{\mathrm d}=(F_{{\mathrm d},x},F_{{\mathrm d},y},F_{{\mathrm d},z})$ are the measured and desired contact forces, and $\mathbf{M}$, $\mathbf{D}$, $\mathbf{K}$ are diagonal, positive-definite virtual mass, damping, and stiffness matrices. Since the objective is pure force regulation rather than position tracking, we set $\mathbf{p} = \mathbf{p}_{\mathrm d}$ and $\mathbf{K} = \mathbf{0}$, disabling the stiffness term.

\begin{figure}
    \centering
    \includegraphics[width=1.0\linewidth]{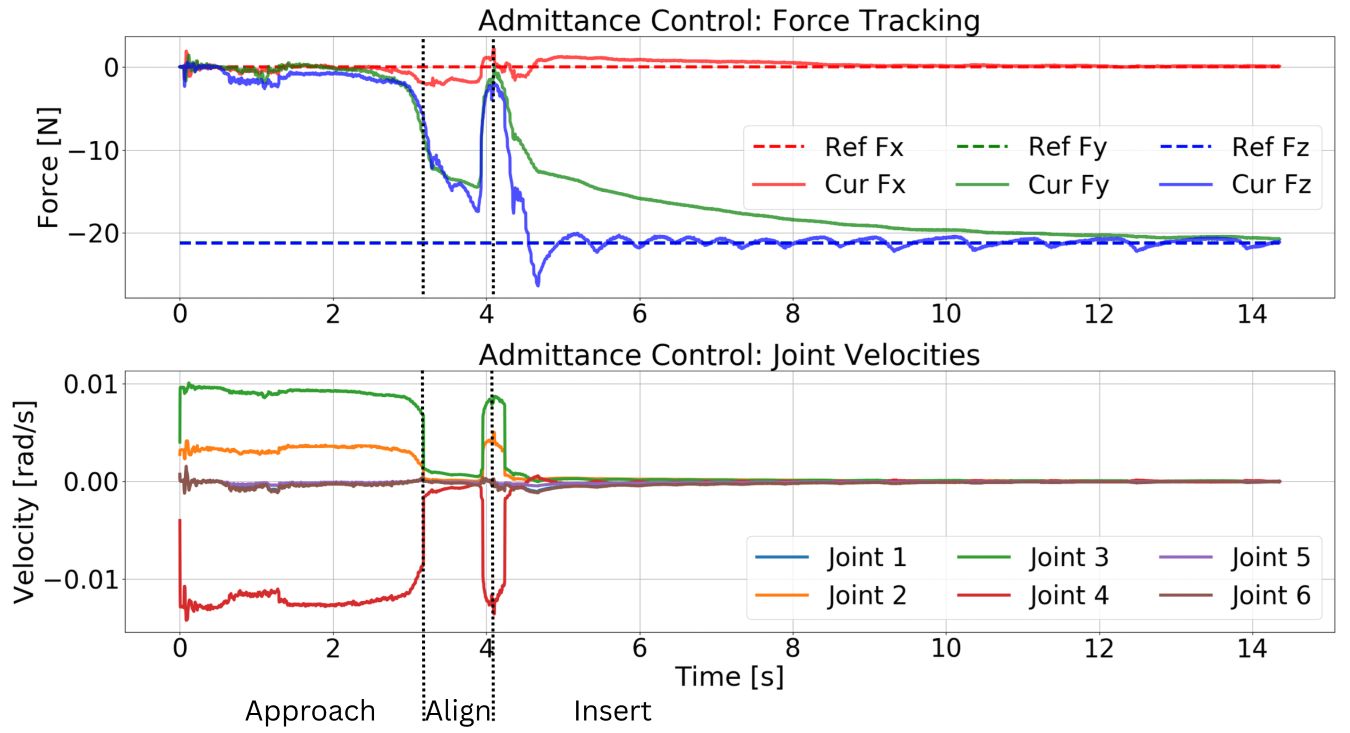}
    \caption{Example of part insertion using admittance control, corresponding to placement of part 5 on top of four legs during the tower assembly (Fig.~\ref{fig:tower_step5}). The plot shows the measured contact force along the insertion axis and the resulting commanded joint velocities over time. Three insertion phases are visible in the force response: an \emph{approach} phase, an \emph{alignment} phase, and an \emph{insertion} phase.}
    \label{fig:admittance}
\end{figure}
Discretizing the acceleration as $\mathbf{\ddot{p}} \approx (\mathbf{v}_k - \mathbf{v}_{k-1})/\Delta t$ and substituting $\mathbf{\dot{p}} = \mathbf{v}_k$ yields the discrete-time update law for the translational end-effector velocity $\mathbf{v}_k \in \mathbb{R}^3$:
\begin{equation}
    \mathbf{v}_k = (\mathbf{M} + \Delta t\, \mathbf{D})^{-1} \Big[ \mathbf{M} \mathbf{v}_{k-1} + \Delta t\, \mathbf{e}_{\mathrm f} \Big],
    \label{eq:admittance}
\end{equation}
where $\mathbf{M}$ and $\mathbf{D}$ are restricted here to their translational components. The Cartesian velocity command is then mapped to joint velocities via the manipulator's pseudo-inverse Jacobian,
\begin{equation}
    \dot{\boldsymbol\theta} = J^\dagger(\boldsymbol\theta)\, v_k.
\end{equation}

To suppress oscillations and improve settling time as the end-effector approaches the target contact force, we apply a gain-scheduling rule to the damping term. Let $e_{\mathrm f,z} = F_{\mathrm d,z} - F_z$ denote the component of the force error $\mathbf{e}_{\mathrm f}$ along the insertion axis. When $|e_{\mathrm f,z}|$ falls below a fraction $\alpha \in (0,1)$ of the target force magnitude $|F_{\mathrm d,z}|$, the damping matrix $\mathbf{D}$ in \eqref{eq:admittance} is replaced by
\begin{equation}
    \mathbf{D}^* = 
    \begin{cases} 
      \gamma\mathbf{D} & \text{if } |e_{\mathrm f,z}| < \alpha |F_{\mathrm d,z}|, \\
      \mathbf{D} & \text{otherwise,}
   \end{cases}
\end{equation}
where $\gamma > 1$ is the damping gain factor. By \eqref{eq:admittance}, raising the damping as the contact force approaches its target reduces the velocity produced by a given force error, which suppresses oscillatory motion and improves settling time during the final stage of insertion. Empirically, $\gamma = 5$ and $\alpha = 0.7$ gave the best trade-off between responsiveness and stability. The admittance loop runs at $500$~Hz ($\Delta t = 0.002$~s) with
\begin{equation}
    \begin{split}
        &\mathbf{M} = \mathrm{diag}(2.1,\ 2.1,\ 1.1) \ \mathrm{[kg]},\\
        &\mathbf{D} = \mathrm{diag}(5000.0,\ 5000.0,\ 5000.0) \ \mathrm{[N \cdot s/m]}.\\
    \end{split}
\end{equation}

The reference force vector $\mathbf{F}_{\mathrm d}$ is assigned as
\begin{align*}
    \mathbf{F}_{\mathrm d} &= f_{\mathrm d} \, \hat{\mathbf{n}}, \\
    \hat{\mathbf{n}} &=\frac{\mathbf{p}_\text{final}-\mathbf{p}_\text{current}}{\|\mathbf{p}_\text{final}-\mathbf{p}_\text{current}\|},
\end{align*}
where $\hat{\mathbf{n}}$ is the unit vector pointing from $\mathbf{p}_\text{current}$, the end-effector position at the start of the admittance control loop, toward $\mathbf{p}_\text{final}$, the position at the end of the assembly trajectory. The force magnitude $f_{\mathrm d} = 30$~N was chosen empirically: it is large enough to complete insertion reliably despite fit variation in the 3D-printed parts, while remaining low enough to avoid damaging them or displacing the subassembly.

Fig.~\ref{fig:admittance} shows the measured force feedback and resulting joint velocity commands during insertion of part 5 of the tower assembly (Fig.~\ref{fig:tower_step5}), in which three distinct insertion phases are visible. During the \emph{approach} phase, the end-effector moves along the direction of the reference force vector $\mathbf{F}_{\mathrm d}$ until contact is detected (left dashed line). During the \emph{alignment} phase, the admittance controller adjusts the end-effector position so the peg---or pegs, in the multi-peg case shown---settles into the hole. Once alignment is complete, indicated by the contact force dropping close to zero (right dashed line), the controller enters the \emph{insertion} phase, pushing the part until the target force is reached and insertion is confirmed.


 \balance
\bibliographystyle{IEEEtran}
\bibliography{ref}

\end{document}